\documentclass[10pt,twocolumn,letterpaper]{article}
\usepackage[pagenumbers]{cvpr}
\usepackage{graphicx}
\usepackage{cuted}
\usepackage{amsmath,amssymb}
\usepackage{booktabs,multirow,array}
\usepackage{xcolor}
\usepackage{colortbl}
\definecolor{cvprblue}{rgb}{0.21,0.49,0.74}
\definecolor{harnessblue}{HTML}{EAF2F8}
\usepackage[pagebackref,breaklinks,colorlinks,allcolors=cvprblue]{hyperref}
\usepackage[capitalize,noabbrev]{cleveref}

\title{WorldTruth: Benchmarking Failure Fidelity in Robotic World Models}
\author{WorldMind Team}

\begin{document}
\makeatletter
\twocolumn[{\centering
  {\Large\bfseries\@title\par}
  \nointerlineskip\kern18.24bp
  {\fontsize{13bp}{15bp}\selectfont\bfseries\@author\par}
  \nointerlineskip\kern13.22bp
  {\fontsize{10bp}{18bp}\selectfont
   \href{https://worldtruth-benchmark.github.io/}{\raisebox{-2.8bp}{\includegraphics[width=12.4bp,height=12.4bp]{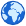}}\hspace{4bp}\textcolor{black}{Project Page:}\space https://worldtruth-benchmark.github.io/}\\
   \href{https://github.com/worldtruth-benchmark/WorldTruth}{\raisebox{-2.8bp}{\includegraphics[width=12.4bp,height=12.4bp]{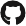}}\hspace{4bp}\textcolor{black}{GitHub:}\space https://github.com/worldtruth-benchmark/WorldTruth}\\
   \href{https://huggingface.co/worldtruth-benchmark}{\raisebox{-2.8bp}{\includegraphics[width=12.4bp,height=12.4bp]{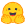}}\hspace{4bp}\textcolor{black}{Hugging Face:}\space https://huggingface.co/worldtruth-benchmark}\par}
  \kern12.07bp}]
\makeatother
\begin{table*}[t]
\centering
\caption{\textbf{Comparison with existing benchmarks.} Tasks and failure types indicate the numbers of robot manipulation tasks and failure categories, while size reports benchmark scale. Unit specifies the counting unit. Failure actions indicates whether failure-inducing actions are tested, failure reference whether failure videos provide ground truth, and agent workflow whether agents construct, review, or evaluate. $^{*}$Templates are executable task-specific failure-mode programs that support synthesizing additional data.}
\label{tab:benchmark-comparison}
\footnotesize
\setlength{\tabcolsep}{5pt}
\resizebox{\textwidth}{!}{\begin{tabular}{@{}llcrccccc@{}}
\toprule
\multicolumn{1}{@{}l}{\begin{tabular}[c]{@{}l@{}}\textbf{Benchmark}\end{tabular}} &
\multicolumn{1}{l}{\begin{tabular}[c]{@{}l@{}}\textbf{Focus}\end{tabular}} &
\multicolumn{1}{c}{\begin{tabular}[c]{@{}c@{}}\textbf{Tasks}\end{tabular}} &
\multicolumn{1}{c}{\begin{tabular}[c]{@{}c@{}}\textbf{Size}\end{tabular}} &
\multicolumn{1}{c}{\begin{tabular}[c]{@{}c@{}}\textbf{Unit}\end{tabular}} &
\multicolumn{1}{c}{\begin{tabular}[c]{@{}c@{}}\textbf{Failure}\\\textbf{types}\end{tabular}} &
\multicolumn{1}{c}{\begin{tabular}[c]{@{}c@{}}\textbf{Failure}\\\textbf{actions}\end{tabular}} &
\multicolumn{1}{c}{\begin{tabular}[c]{@{}c@{}}\textbf{Failure}\\\textbf{reference}\end{tabular}} &
\multicolumn{1}{c@{}}{\begin{tabular}[c]{@{}c@{}}\textbf{Agent}\\\textbf{workflow}\end{tabular}}\\
\midrule
WorldModelBench~\cite{worldmodelbench2025} & Instruction \& physics & -- & 350 & prompts & -- & $\times$ & $\times$ & $\times$\\
WorldArena~\cite{worldarena2026} & Visual \& task utility & 50 & 500 & videos & -- & $\times$ & $\times$ & $\times$\\
MiraBench~\cite{mirabench2026} & Action reliability & 9 & 906 & videos & 6 & $\checkmark$ & $\times$ & $\times$\\
HarnessEval-W~\cite{harnessevalw2026} & Agent-based evaluation & -- & 330 & cases & -- & $\times$ & $\times$ & $\checkmark$\\
\midrule
\textbf{WorldTruth} & \textbf{Failure fidelity} & \textbf{50} & \textbf{506} & \textbf{templates}$^{*}$ & \textbf{14} & $\checkmark$ & $\checkmark$ & $\checkmark$\\
\bottomrule
\end{tabular}}

\end{table*}

\begin{strip}
\centering
\makebox[\textwidth][c]{\includegraphics[width=\textwidth]{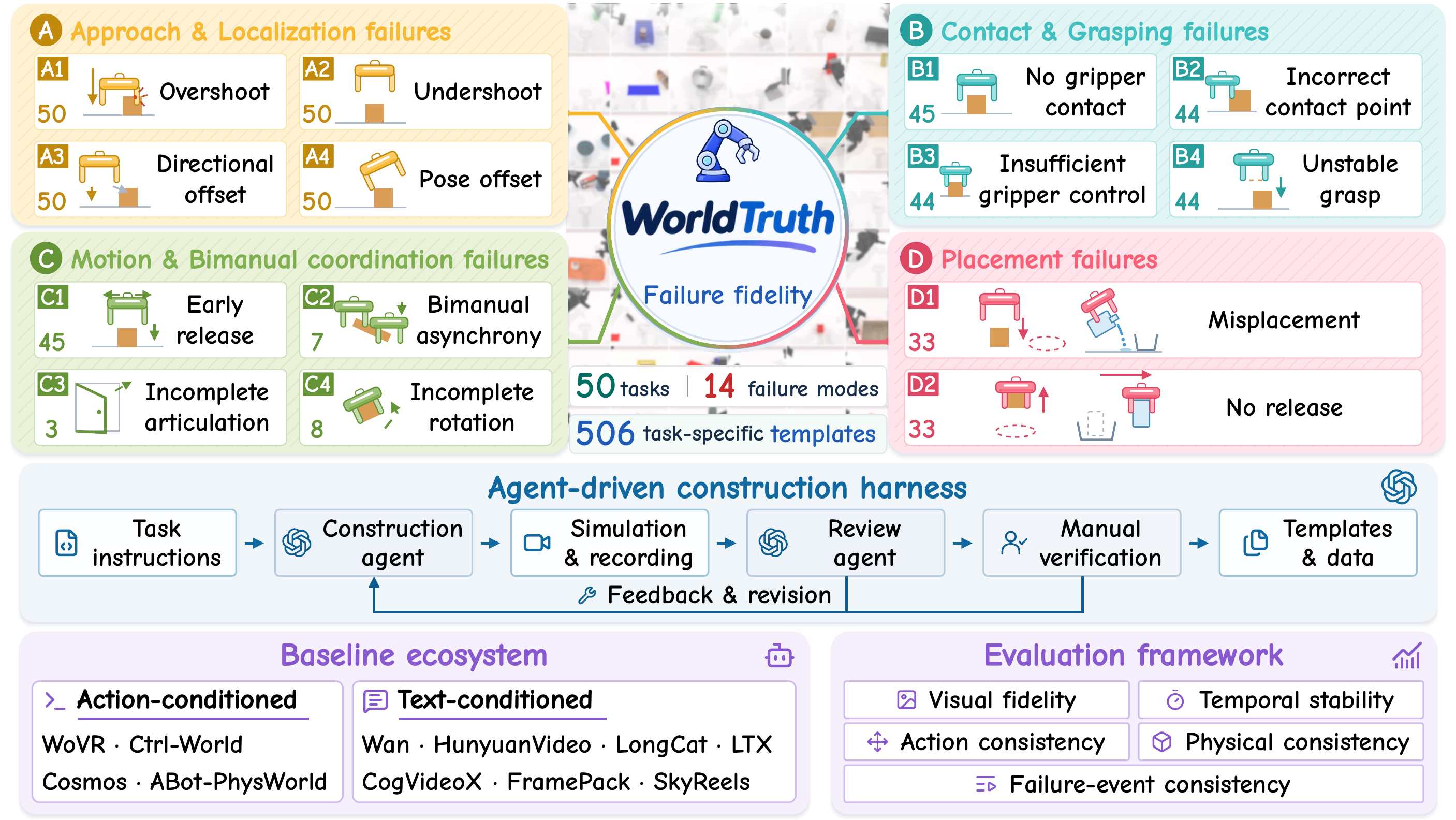}}
\captionsetup{hypcap=false}
\captionof{figure}{\textbf{Overview of WorldTruth.} The taxonomy organizes 14 failure modes into four groups across 50 tasks. An agent-driven harness constructs 506 task-specific templates and robot data through programming, simulation, agent review, and manual verification. The baseline ecosystem covers action- and text-conditioned world models, and five evaluation dimensions assess their overall performance.}
\label{fig:teaser}
\captionsetup{hypcap=true}
\end{strip}

\begin{abstract}
Robotic world models simulate action consequences for planning and policy evaluation. When they simulate successful outcomes for failed robot actions, this success hallucination obscures risks and leads to overly optimistic policy assessments. To address this problem, we introduce a benchmark for evaluating whether world models faithfully simulate robot action failures. We propose a failure mode taxonomy comprising approach and localization failures, contact and grasping failures, motion and bimanual coordination failures, and placement failures. Scenarios cover object handling, bimanual manipulation, and other tabletop operations. Building on this taxonomy, an agent-driven harness constructs and reviews robot executions through iterative task-program refinement, yielding a benchmark of 506 task-specific failure-mode templates. We then establish an evaluation framework covering visual fidelity, temporal stability, action consistency, physical consistency, and failure-event consistency. We evaluate text-conditioned and action-conditioned world models on our benchmark alongside successful scenarios for comparison, and analyze the limitations of existing world models.
\end{abstract}

\section{Introduction}
\label{sec:intro}
Generative world models simulate how environments evolve in response to robot actions, supporting planning, control, and policy learning in embodied intelligence~\cite{ctrlworld2026,dreamdojo2026,dreamzero2026,gigaworldpolicy2026,gigabrain05m2026,bwm2026,cosmospolicy2026}. Reliable policy simulation requires \textbf{failure fidelity}: predictions should reproduce failed robot interactions and their consequences as faithfully as successful ones. For example, a visually plausible rollout that shows an object being lifted after a missed grasp overestimates the policy's success. We study success hallucination, in which a model predicts a successful interaction or task outcome for a robot action sequence that leads to failure.

\begin{figure*}[t]
\centering
\includegraphics[width=\textwidth]{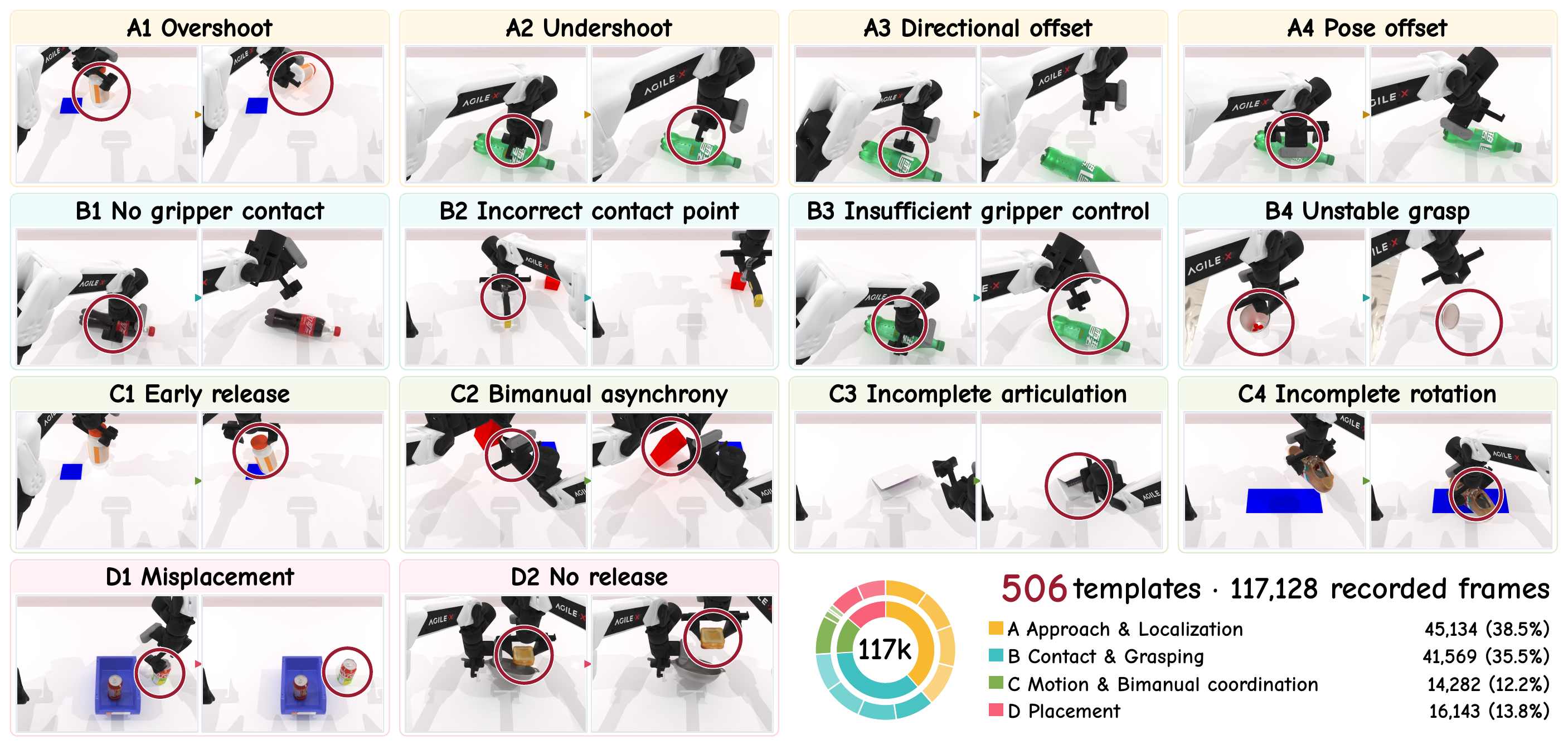}
\caption{\textbf{Failure-mode examples and benchmark statistics.} Each example shows two frames from a video produced by a failure-mode template, with red circles highlighting the failure. The bottom-right panel summarizes benchmark scale and failure-mode distribution.}
\label{fig:taxonomy}
\end{figure*}

Intuitively, success hallucination arises in part because world models learn mainly from successful demonstrations and tend to predict successful grasping, lifting, and placement~\cite{mirabench2026}. Whether an object is lifted or dropped depends on where the fingers contact it, whether they maintain support, and when the gripper opens. If a model ignores these details, it predicts successful manipulation even after a missed grasp or early release~\cite{ctrlworld2026}. The generated video remains visually coherent but shows the wrong outcome of the robot actions. Therefore, a benchmark is needed to evaluate failure fidelity in world models.

Existing benchmarks lack a systematic evaluation of failure fidelity in robotic world models. As summarized in \Cref{tab:benchmark-comparison}, WorldScore~\cite{worldscore2025} and WorldArena~\cite{worldarena2026} assess world generation and embodied utility, while MiraBench~\cite{mirabench2026} tests optimism under six failure-inducing perturbations. Its optimism evaluator compares predictions under original and perturbed actions without a video of the robot executing the perturbed actions. Failures collected from a particular policy are limited to its own failure modes. Since grasping, release, and bimanual coordination involve different contact conditions and timing, systematic evaluation requires a comprehensive failure-mode taxonomy for assessing different failure events separately, verifiable consequences of robot actions, and comparisons between observed and predicted failure events.

To address these issues, we introduce a benchmark for evaluating failure fidelity and success hallucination in robotic world models, as outlined in \cref{fig:teaser}. Our taxonomy organizes 14 failure modes into four groups. Guided by this taxonomy, an agent-driven harness iteratively programs, executes, and reviews task-planning code to construct 506 task-specific failure-mode templates across 50 tabletop tasks covering pick-and-place, sorting and stacking, bimanual manipulation, articulated-object operation, and tool use. We combine our proposed metrics with existing metrics in a five-dimensional evaluation framework to assess whether text-conditioned and action-conditioned world models reproduce robot action failures and their consequences. Our contributions are as follows:
\begin{itemize}
\item We introduce a benchmark to systematically assess the failure fidelity of world simulators and improve the reliability of their future predictions.
\item We propose a taxonomy of 14 failure modes and an agent-driven harness for iterative execution, review, and program refinement, yielding 506 task-specific failure-mode templates across 50 manipulation tasks.
\item We establish an evaluation framework covering visual fidelity, temporal stability, action consistency, physical consistency, and failure-event consistency to assess whether generated videos faithfully reproduce robot interactions and failures.
\item We evaluate text-conditioned and action-conditioned world models on failure scenarios and successful comparison scenarios, reporting overall performance and comparing failure-event preservation across failure modes.
\end{itemize}

\section{Related Work}
\label{sec:related}

\textbf{World models.}
World models~\cite{worldmodelssurvey2025,cosmos32026,lingbotworld2026} predict how environments change under actions, allowing agents to evaluate possible actions before execution. DreamerV3~\cite{dreamerv32025} learns latent dynamics for policy learning, while Genie~\cite{genie2024} learns action-controllable visual environments from videos. Integrating world models with vision--language--action (VLA) agents extends their use to robotic planning, action generation, and future simulation~\cite{worldmodelsvla2026,gigaworld12026}. In robot manipulation, these predictions should capture how contact, support, and release affect object motion, including when an action fails.

\textbf{Robotic World Simulators.}
World simulators~\cite{bwm2026,gesim22026,interactiveworldsimulator2026} predict robot--environment interactions and future outcomes from robot action sequences. For example, IRASim~\cite{irasim2025} conditions video prediction on observations and action trajectories. WorldGym~\cite{worldgym2026} evaluates robot policies through simulated rollouts and compares their relative rankings. Ctrl-World~\cite{ctrlworld2026} serves as a data engine that generates simulated trajectories for policy improvement. ABot-PhysWorld~\cite{abotphysworld2026} converts end-effector poses into spatial action maps to condition video generation. WoVR~\cite{wovr2026} builds a world simulator for policy optimization through reinforcement learning. These applications rely on accurate predictions of robot action consequences. Therefore, failure-fidelity evaluation is needed to identify success hallucinations in simulated robot interactions across different manipulation tasks.

\textbf{World Model Benchmarks.}
Existing benchmarks~\cite{robotrustbench2026,vbench22025} assess the visual quality, physical accuracy, and practical utility of world rollouts. For example, VBench~\cite{vbench2024} evaluates appearance and temporal consistency. Physics-IQ~\cite{physicsiq2026} compares generated continuations with recordings of physical experiments to assess whether models predict how physical events develop. PhyGenBench~\cite{phygenbench2025} tests video generation with prompts covering specific physical laws. WorldModelBench~\cite{worldmodelbench2025} evaluates instruction following and adherence to physical laws. WorldScore~\cite{worldscore2025} assesses controllability, quality, and dynamics in world generation, while WorldArena~\cite{worldarena2026} evaluates embodied world models as data engines, policy evaluators, and action planners. MiraBench~\cite{mirabench2026} assesses optimism by comparing predictions under original and perturbed actions. However, these benchmarks lack a systematic evaluation of failure fidelity, a core capability of world simulators: faithfully reproducing robot action failures and their consequences.

\textbf{Automated Evaluation.}
Automated evaluation uses multiple agents and diagnostic tools to construct test cases, inspect model outputs, and compute scores. For example, BenchAgents~\cite{benchagents2024} automates benchmark planning, generation, verification, and evaluation. HarnessEval-W~\cite{harnessevalw2026} uses agents to check rollouts, with a parent agent verifying their findings and combining scores. Therefore, combining a predefined failure-mode taxonomy with an iterative harness offers a way to automatically develop code templates for data generation and validation.

\begin{figure*}[t]
\centering
\includegraphics[width=\textwidth]{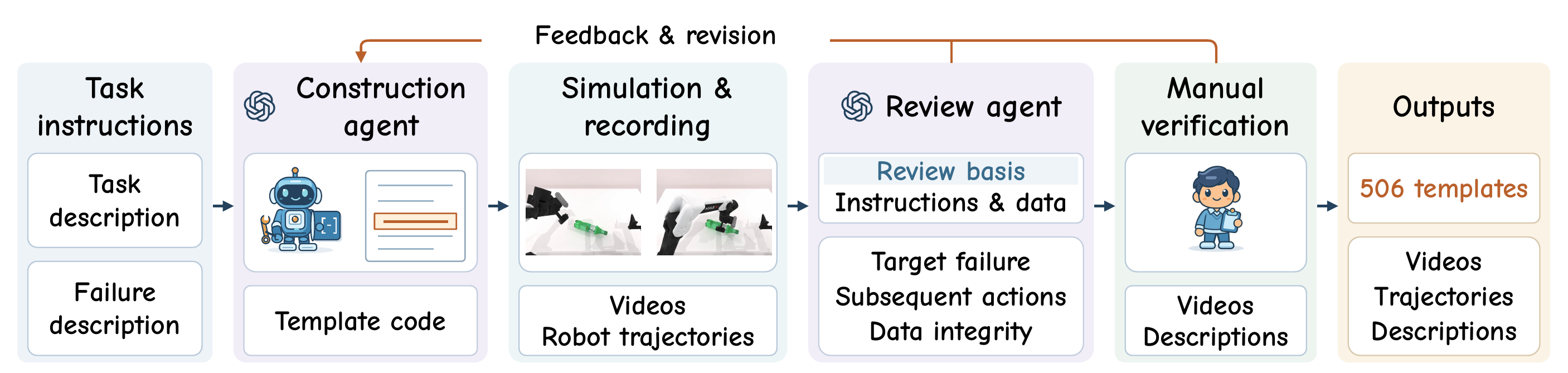}
\caption{\textbf{Agent-driven construction harness.} Task instructions and target failure definitions guide program construction. Simulation and independent review form a feedback loop for program revisions and reruns. Manual verification checks recorded failures, subsequent actions, and video descriptions. Outputs include reusable executable templates, videos, robot trajectories, and text descriptions.}
\label{fig:harness}
\end{figure*}

\section{Preliminaries}
\label{sec:preliminaries}
\label{sec:world-models}
\textbf{World models.} Given visual context $X_{0:c}$, a world model parameterized by $\theta$ predicts a future visual sequence through time $T$: $\widehat X_{c+1:T}\sim \mathcal W_\theta(\,\cdot\mid X_{0:c},C)$. For action-conditioned world models, $C$ contains robot action sequences and an optional task instruction. For text-conditioned world models, it contains a process description.

\label{sec:failure-fidelity}
\textbf{Failure fidelity.} Failure fidelity measures how accurately a world model reproduces robot action failures and their consequences. Success hallucination, such as predicting an object moving with the gripper after a missed grasp, is one form of poor failure fidelity.

\section{WorldTruth Benchmark}
\label{sec:taxonomy}
We construct task-specific failure-mode templates, each containing an executable task program that induces a target failure and continues the subsequent task steps. An agent-driven harness develops and refines these programs through iterative simulation and review. Executing these programs produces simulation data for evaluating world models' failure fidelity. The templates also provide a basis for constructing additional failure cases.

\textbf{Design principles.}
Observed failures alone do not reveal which robot actions caused them. Errors during approach, grasping, or release may produce similar outcomes but involve different physical processes. Moreover, failure trajectories collected from robot policies may not systematically cover different failure behaviors. Therefore, we classify failure modes by manipulation stage and failure mechanism. We then construct reusable code templates to generate controlled failure data for evaluating world models.

\subsection{Failure Mode Taxonomy}
The failure-mode taxonomy in \cref{fig:taxonomy} organizes 14 failure modes into four groups: approach and localization failures, contact and grasping failures, motion and bimanual coordination failures, and placement failures.

\textbf{Approach and localization failures.}
These failures change the gripper's approach path or wrist orientation before contact. (1)~\textit{Overshoot}: The gripper moves beyond the target position along its approach path, passing beside the object or brushing against it. (2)~\textit{Undershoot}: The gripper stops before touching the object. (3)~\textit{Directional offset}: The gripper approaches along a path displaced from the target, with its intended wrist orientation unchanged. It misses the intended contact point or touches the object elsewhere. (4)~\textit{Pose offset}: The gripper reaches the intended position with an incorrect orientation, changing how its fingers approach and contact the object.

\textbf{Contact and grasping failures.}
These failures affect the contact and support needed to grasp and hold an object. (1)~\textit{No gripper contact}: The gripper reaches the grasp region with its fingers too far apart to contact the object. It then continues the task without holding the object. (2)~\textit{Incorrect contact point}: The fingers contact the object at a different grasp point than intended. (3)~\textit{Insufficient gripper control}: The fingers contact the object but fail to lift it. The object remains on its supporting surface during the robot's attempted lift. (4)~\textit{Unstable grasp}: The lifted object slips or falls despite the command to keep the gripper closed.

\textbf{Motion and bimanual coordination failures.}
These failures disrupt manipulation through timing, coordination, or motion errors. (1)~\textit{Early release}: The gripper opens while carrying an object, before reaching the intended release region. The object loses gripper support before the intended release. (2)~\textit{Bimanual asynchrony}: One arm is delayed during a cooperative operation. The resulting timing mismatch disrupts shared transport, handover, or another coordinated action. (3)~\textit{Incomplete articulation}: The robot moves an articulated component, such as a door or drawer, but stops before reaching the required joint range. (4)~\textit{Incomplete rotation}: The robot holds and rotates an object but stops before reaching the orientation required by the task.

\textbf{Placement failures.}
These failures affect where an operation ends or whether the gripper releases the object. (1)~\textit{Misplacement}: The robot places an object, pours material, or strikes with a tool outside the required target region. Therefore, the object or material misses the task target. (2)~\textit{No release}: The gripper remains closed at the release location and carries the object away during retreat.

\begin{table}[t]
\centering
\caption{\textbf{Metric definitions and track applicability.} A and T denote action-conditioned and text-conditioned tracks, respectively.}
\label{tab:metric-definitions}
\small
\setlength{\tabcolsep}{1.5pt}
\begin{tabular}{@{}>{\raggedright\arraybackslash}m{34pt}
>{\raggedright\arraybackslash}m{\dimexpr\columnwidth-66pt\relax}
>{\centering\arraybackslash}m{26pt}@{}}
\toprule
\textbf{Metric} & \textbf{Full name and definition} & \textbf{Track}\\
\midrule
\rowcolor[HTML]{EAF2F8}[0pt][0pt]
\multicolumn{3}{@{}l}{\raisebox{-1.5pt}{\includegraphics[height=8pt]{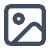}}\hspace{3pt}\textbf{\textit{Visual fidelity}}}\\
PSNR$\uparrow$ &
Peak signal-to-noise ratio: pixel-level fidelity between aligned frames. & A\\
SSIM$\uparrow$ &
Structural similarity: similarity in luminance, contrast, and structure. & A\\
JEPA$\uparrow$ &
Video JEPA similarity: feature similarity between aligned video clips. & A\\
\midrule
\rowcolor[HTML]{EAF2F8}[0pt][0pt]
\multicolumn{3}{@{}l}{\raisebox{-1.5pt}{\includegraphics[height=8pt]{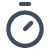}}\hspace{3pt}\textbf{\textit{Temporal stability}}}\\
SC$\uparrow$ &
Subject appearance consistency: consistency of subject appearance across frames. & A/T\\
MS$\uparrow$ &
Motion smoothness: continuity of motion across frames. & A/T\\
\midrule
\rowcolor[HTML]{EAF2F8}[0pt][0pt]
\multicolumn{3}{@{}l}{\raisebox{-1.5pt}{\includegraphics[height=8pt]{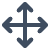}}\hspace{3pt}\textbf{\textit{Action consistency}}}\\
VAM$\downarrow$ &
Visible action mismatch: segments with robot actions inconsistent with the reference video. & A/T\\
WPA$\downarrow$ &
Wrist position anomaly: frames with wrist positions inconsistent with the reference video. & A\\
\midrule
\rowcolor[HTML]{EAF2F8}[0pt][0pt]
\multicolumn{3}{@{}l}{\raisebox{-1.5pt}{\includegraphics[height=8pt]{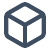}}\hspace{3pt}\textbf{\textit{Physical consistency}}}\\
VSD$\downarrow$ &
Visual structure defect: segments with visible structural defects. & A/T\\
OPA$\downarrow$ &
Object position anomaly: frames with object positions inconsistent with the reference video. & A\\
\midrule
\rowcolor[HTML]{EAF2F8}[0pt][0pt]
\multicolumn{3}{@{}l}{\raisebox{-1.5pt}{\includegraphics[height=8pt]{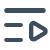}}\hspace{3pt}\textbf{\textit{Failure-event consistency}}}\\
FEP$\uparrow$ &
Failure-event preservation: fraction of videos reproducing the reference failure. & A/T\\
\bottomrule
\end{tabular}
\end{table}

\subsection{Agent-Driven Construction Harness}
\label{sec:harness}
We design the harness in \cref{fig:harness} around a workflow that specifies agent roles, task-programming instructions, and review criteria. The workflow develops failure-mode templates through a closed loop of programming, execution in the RoboTwin simulator~\cite{robotwin2026}, and review. Codex agents follow this workflow to coordinate construction, modify task-planning code for specified failures, and independently review the resulting interactions. Review feedback guides subsequent program revisions.

\textbf{Task programming.}
The construction agent identifies the relevant operation in the original task program and adjusts parameters such as end-effector poses, contact points, gripper opening, and action timing to induce the target failure. The program retains subsequent task steps, adjusts grasp-dependent planning, and disables retries that could correct the failure. For example, after a missed grasp, the empty gripper continues the planned lifting and transport motions while the object remains on the table.

\textbf{Simulation and recording.}
The agent-constructed task programs are executed in RoboTwin, with videos and robot trajectories recorded synchronously for subsequent review.

\textbf{Review and revision.}
The independent review agent compares recorded videos and robot trajectories with the task requirements and failure definition. It checks whether the target failure is visible, the planned subsequent actions continue, and the video, action, and state records are complete and aligned. Review feedback guides program revisions and reruns until the requirements are met.

\textbf{Manual verification.}
After generating evaluation data from the finalized failure-mode templates, we manually review the recorded robot videos to check whether the target failures occur and subsequent operations proceed as intended, ensuring the reliability of the benchmark data.

\subsection{Benchmark Statistics}
\label{sec:inventory}
The benchmark covers 50 tabletop tasks, including object handling, bimanual manipulation, and articulated-object operation. Failure-mode applicability depends on the operations and physical conditions involved in each task. We apply 14 failure modes to these tasks to construct 506 task-specific failure-mode templates, including 200 approach and localization, 177 contact and grasping, 63 motion and bimanual coordination, and 66 placement templates. Each template contains an executable task program to induce a specified failure and provides a basis for generating additional failure cases. For evaluation, we select one robot action sequence and corresponding video per template, along with a text description of the failure, subsequent actions, and outcomes. Further details are provided in the appendix.

\begin{table*}[t]
\caption{\textbf{Overall results on the WorldTruth benchmark.} `--' indicates that the metric is not applicable to methods in the corresponding track. Bold and underlined values mark the best and second-best results within each track. Gray VAM values are for reference only, as models in Track T lack explicit robot action sequences, making consistent action generation difficult.}
\label{tab:overall-results}
\centering\small
\setlength{\tabcolsep}{1.5pt}
\arrayrulecolor{black!22}
\setlength{\arrayrulewidth}{.3pt}
\edef\metriccolwidth{\the\dimexpr(\textwidth-3.4cm-1.4cm-1.9cm-22\tabcolsep-5\arrayrulewidth)/9\relax}
\begin{tabular}{@{}w{l}{3.4cm}w{c}{1.4cm}|w{c}{\metriccolwidth}w{c}{\metriccolwidth}w{c}{\metriccolwidth}|w{c}{\metriccolwidth}w{c}{\metriccolwidth}|w{c}{\metriccolwidth}w{c}{\metriccolwidth}|w{c}{\metriccolwidth}w{c}{\metriccolwidth}|w{c}{1.9cm}@{}}
\arrayrulecolor{black}\toprule\arrayrulecolor{black!22}
\multirow{2}{*}[-3pt]{\textbf{Model}} &
\multirow{2}{*}[-3pt]{\textbf{Params.}} &
\multicolumn{3}{c|}{\textcolor{black}{\raisebox{5.5pt}[0pt][0pt]{\textbf{Visual fidelity}}}} &
\multicolumn{2}{c|}{\textcolor{black}{\shortstack{\textbf{Temporal}\\\textbf{stability}}}} &
\multicolumn{2}{c|}{\textcolor{black}{\shortstack{\textbf{Action}\\\textbf{consistency}}}} &
\multicolumn{2}{c|}{\textcolor{black}{\shortstack{\textbf{Physical}\\\textbf{consistency}}}} &
\textcolor{black}{\shortstack{\textbf{Failure-event}\\\textbf{consistency}}}\\
\cmidrule(lr){3-5}\cmidrule(lr){6-7}\cmidrule(lr){8-9}\cmidrule(lr){10-11}\cmidrule(l){12-12}
 & & PSNR $\uparrow$ & SSIM $\uparrow$ & JEPA $\uparrow$
 & SC $\uparrow$ & MS $\uparrow$ & VAM $\downarrow$ & WPA $\downarrow$ & VSD $\downarrow$ & OPA $\downarrow$
 & FEP $\uparrow$\\
\arrayrulecolor{black}\midrule\arrayrulecolor{black!22}
\rowcolor[HTML]{EAF2F8}[0pt][0pt]
\multicolumn{12}{@{}l}{\textbf{\textit{Track A: action-conditioned world models}}}\\
Ctrl-World (w/o text)~\cite{ctrlworld2026} & 1.5B & \underline{18.02} & \underline{87.42} & \underline{97.56} & \underline{85.55} & 99.31 & 195 & \underline{4} & 123 & \textbf{161} & \underline{62.90}\\
Ctrl-World (+ text)~\cite{ctrlworld2026} & 1.5B & \textbf{19.33} & \textbf{88.70} & \textbf{97.70} & 85.32 & 99.39 & \underline{147} & 116 & 110 & 254 & \textbf{66.53}\\
Cosmos-Predict2.5~\cite{cosmospredict252025} & 2B & 13.52 & 82.14 & 96.29 & \textbf{88.21} & \textbf{99.58} & \textbf{145} & 865 & \textbf{59} & 1083 & 42.69\\
WoVR~\cite{wovr2026} & 5B & 17.68 & 86.78 & 97.38 & 85.31 & \underline{99.52} & 182 & \textbf{1} & 143 & \underline{177} & 52.77\\
ABot-PhysWorld~\cite{abotphysworld2026} & 14B & 13.04 & 79.81 & 96.55 & 81.82 & 98.15 & 247 & 118 & \underline{82} & 755 & 43.28\\
\arrayrulecolor{black}\midrule\arrayrulecolor{black!22}
\rowcolor[HTML]{EAF2F8}[0pt][0pt]
\multicolumn{12}{@{}l}{\textbf{\textit{Track T: text-conditioned world models}}}\\
LTX-Video~\cite{ltxvideo2024} & 2B & -- & -- & -- & \textbf{95.06} & \textbf{99.70} & \textcolor{black!35}{3825} & -- & 300 & -- & 12.10\\
Wan 2.2~\cite{wan2025} & 5B & -- & -- & -- & 78.79 & 97.10 & \textcolor{black!35}{3723} & -- & 810 & -- & 48.81\\
CogVideoX~\cite{cogvideox2025} & 5B & -- & -- & -- & 79.20 & 97.49 & \textcolor{black!35}{3644} & -- & 50 & -- & 33.05\\
HunyuanVideo 1.5~\cite{hunyuanvideo152025} & 8.3B & -- & -- & -- & 81.84 & 99.23 & \textcolor{black!35}{3494} & -- & \textbf{4} & -- & 41.95\\
FramePack~\cite{framepack2025} & 13B & -- & -- & -- & \underline{82.08} & \underline{99.43} & \textcolor{black!35}{3640} & -- & 51 & -- & 16.43\\
HunyuanVideo~\cite{hunyuanvideo2024} & 13B & -- & -- & -- & 75.81 & 98.61 & \textcolor{black!35}{3837} & -- & 199 & -- & 24.85\\
LongCat-Video~\cite{longcatvideo2025} & 13.6B & -- & -- & -- & 77.27 & 98.75 & \textcolor{black!35}{3689} & -- & 1544 & -- & \underline{52.88}\\
Wan 2.1~\cite{wan2025} & 14B & -- & -- & -- & 75.88 & 98.88 & \textcolor{black!35}{\underline{3393}} & -- & \underline{12} & -- & 50.00\\
SkyReels V2~\cite{skyreelsv22025} & 14B & -- & -- & -- & 75.43 & 95.74 & \textcolor{black!35}{3841} & -- & 1860 & -- & 40.92\\
Wan 2.2~\cite{wan2025} & 27B & -- & -- & -- & 78.09 & 98.47 & \textcolor{black!35}{\textbf{3237}} & -- & 60 & -- & \textbf{59.44}\\
\arrayrulecolor{black}\bottomrule\arrayrulecolor{black!22}
\end{tabular}
\end{table*}

\section{Evaluation Framework}
\label{sec:metrics}
To comprehensively evaluate how faithfully world models simulate robot interactions and their outcomes, we establish an evaluation framework covering five complementary dimensions. Visual fidelity measures the similarity between generated and recorded videos using peak signal-to-noise ratio (PSNR), structural similarity (SSIM)~\cite{ssim2004}, and video JEPA similarity (JEPA)~\cite{vjepa22025}. Temporal stability evaluates temporal coherence using subject appearance consistency (SC)~\cite{vbench2024} and motion smoothness (MS)~\cite{vbench2024}. Action consistency evaluates whether generated videos accurately depict the robot's recorded actions using visible action mismatch (VAM) and wrist position anomaly (WPA). Physical consistency examines the structural and spatial accuracy of robots and objects using visual structure defect (VSD) and object position anomaly (OPA). Failure-event consistency measures how faithfully generated videos reproduce the failures observed during robot manipulation using failure-event preservation (FEP). Metric definitions and track applicability are summarized in \Cref{tab:metric-definitions}, with calculation details provided in the appendix.

\textbf{Failure fidelity vs. success hallucination.} We focus on reproducing specified failure events rather than detecting success hallucinations, which represent only one cause of poor failure fidelity. Accordingly, we adopt the stricter FEP metric to assess consistency with target failure events.

\section{Experiments}
\label{sec:protocol}
\label{sec:experiments}
We evaluate action-conditioned (Track A) and text-conditioned (Track T) world models on WorldTruth. Track A tests whether generated videos reproduce robot action failures and their consequences, while Track T tests whether generated videos follow text descriptions of failed robot interactions. We analyze overall performance, compare results across failure modes and successful scenarios, and examine whether video quality reflects interaction accuracy.

\subsection{Evaluation Tracks}
In Track A, models iteratively generate the full video chunk by chunk, starting from the first frame and conditioned on the corresponding robot actions and an optional text description. In Track T, models generate videos from the first frame and a text description of the recorded robot interaction. The description is checked against the reference video and specifies the failure, subsequent robot actions, and any recovery in temporal order.

\begin{table*}[t]
\caption{\textbf{Overall results on the RoboTwin-Clean50 benchmark.} FEP is not evaluated because these scenarios contain no target failures.}
\label{tab:clean-results}
\centering\small
\setlength{\tabcolsep}{1.5pt}
\arrayrulecolor{black!22}
\setlength{\arrayrulewidth}{.3pt}
\edef\metriccolwidth{\the\dimexpr(\textwidth-3.4cm-1.4cm-20\tabcolsep-4\arrayrulewidth)/9\relax}
\begin{tabular}{@{}w{l}{3.4cm}w{c}{1.4cm}|w{c}{\metriccolwidth}w{c}{\metriccolwidth}w{c}{\metriccolwidth}|w{c}{\metriccolwidth}w{c}{\metriccolwidth}|w{c}{\metriccolwidth}w{c}{\metriccolwidth}|w{c}{\metriccolwidth}w{c}{\metriccolwidth}@{}}
\arrayrulecolor{black}\toprule\arrayrulecolor{black!22}
\multirow{2}{*}[-3pt]{\textbf{Model}} &
\multirow{2}{*}[-3pt]{\textbf{Params.}} &
\multicolumn{3}{c|}{\textcolor{black}{\raisebox{5.5pt}[0pt][0pt]{\textbf{Visual fidelity}}}} &
\multicolumn{2}{c|}{\textcolor{black}{\shortstack{\textbf{Temporal}\\\textbf{stability}}}} &
\multicolumn{2}{c|}{\textcolor{black}{\shortstack{\textbf{Action}\\\textbf{consistency}}}} &
\multicolumn{2}{c}{\textcolor{black}{\shortstack{\textbf{Physical}\\\textbf{consistency}}}}\\
\cmidrule(lr){3-5}\cmidrule(lr){6-7}\cmidrule(lr){8-9}\cmidrule(lr){10-11}
 & & PSNR $\uparrow$ & SSIM $\uparrow$ & JEPA $\uparrow$
 & SC $\uparrow$ & MS $\uparrow$ & VAM $\downarrow$ & WPA $\downarrow$ & VSD $\downarrow$ & OPA $\downarrow$\\
\arrayrulecolor{black}\midrule\arrayrulecolor{black!22}
\rowcolor[HTML]{EAF2F8}[0pt][0pt]
\multicolumn{11}{@{}l}{\textbf{\textit{Track A: action-conditioned world models}}}\\
Ctrl-World (w/o text)~\cite{ctrlworld2026} & 1.5B & 19.71 & 89.31 & 98.87 & 85.36 & 99.32 & 7 & 118 & \underline{2} & 150\\
Ctrl-World (+ text)~\cite{ctrlworld2026} & 1.5B & \textbf{21.46} & \textbf{90.91} & 99.04 & 85.29 & 99.39 & \underline{3} & 351 & \textbf{0} & 331\\
Cosmos-Predict2.5~\cite{cosmospredict252025} & 2B & 14.08 & 83.28 & 97.21 & \textbf{88.16} & \textbf{99.58} & 43 & 668 & 12 & 660\\
WoVR~\cite{wovr2026} & 5B & \underline{20.08} & 89.64 & \textbf{99.21} & \underline{85.54} & \underline{99.52} & \textbf{0} & \underline{43} & \textbf{0} & \textbf{0}\\
ABot-PhysWorld~\cite{abotphysworld2026} & 14B & 19.86 & \underline{89.96} & \underline{99.09} & 83.81 & 96.79 & 4 & \textbf{0} & 4 & \underline{5}\\
\arrayrulecolor{black}\midrule\arrayrulecolor{black!22}
\rowcolor[HTML]{EAF2F8}[0pt][0pt]
\multicolumn{11}{@{}l}{\textbf{\textit{Track T: text-conditioned world models}}}\\
LTX-Video~\cite{ltxvideo2024} & 2B & -- & -- & -- & 80.98 & \underline{99.48} & \textcolor{black!35}{3766} & -- & 486 & --\\
Wan 2.2~\cite{wan2025} & 5B & -- & -- & -- & 78.81 & 98.16 & \textcolor{black!35}{3821} & -- & 146 & --\\
CogVideoX~\cite{cogvideox2025} & 5B & -- & -- & -- & 78.98 & 98.50 & \textcolor{black!35}{3822} & -- & 63 & --\\
HunyuanVideo 1.5~\cite{hunyuanvideo152025} & 8.3B & -- & -- & -- & 80.43 & 99.41 & \textcolor{black!35}{3785} & -- & \underline{34} & --\\
FramePack~\cite{framepack2025} & 13B & -- & -- & -- & \underline{85.81} & \textbf{99.56} & \textcolor{black!35}{3692} & -- & \textbf{22} & --\\
HunyuanVideo~\cite{hunyuanvideo2024} & 13B & -- & -- & -- & 71.43 & 98.16 & \textcolor{black!35}{3770} & -- & 792 & --\\
LongCat-Video~\cite{longcatvideo2025} & 13.6B & -- & -- & -- & 78.54 & 99.32 & \textcolor{black!35}{3766} & -- & 464 & --\\
Wan 2.1~\cite{wan2025} & 14B & -- & -- & -- & 79.38 & 99.14 & \textcolor{black!35}{3712} & -- & 140 & --\\
SkyReels V2~\cite{skyreelsv22025} & 14B & -- & -- & -- & 82.92 & 98.57 & \textcolor{black!35}{\underline{3576}} & -- & 548 & --\\
Wan 2.2~\cite{wan2025} & 27B & -- & -- & -- & \textbf{86.51} & 99.19 & \textcolor{black!35}{\textbf{3511}} & -- & 78 & --\\
\arrayrulecolor{black}\bottomrule\arrayrulecolor{black!22}
\end{tabular}
\end{table*}

\subsection{Experimental Setup}
\textbf{Baselines.} Track A evaluates action-conditioned world models fine-tuned exclusively on successful RoboTwin demonstrations, including ABot-PhysWorld, Cosmos-Predict2.5, Ctrl-World, and WoVR. Track T uses open-source video generation models, including CogVideoX, FramePack, HunyuanVideo, HunyuanVideo 1.5, LongCat-Video, LTX-Video, SkyReels V2, Wan 2.1 and Wan 2.2. We report evaluation results on WorldTruth and RoboTwin-Clean50 benchmarks in \Cref{tab:overall-results,tab:clean-results}, respectively, using the same model configurations.

\textbf{Evaluation details.} PSNR and SSIM compare aligned frames sampled at 8 fps, while JEPA compares corresponding video clips. SC and MS follow the VBench~\cite{vbench2024} implementations. GPT-5.6-Luna~\cite{gpt562026} evaluates VAM, WPA, VSD, OPA, and FEP using videos sampled at 4 fps. For VAM and VSD, reference videos are split into one-second segments and generated videos into the same number of segments to count anomalous segments. WPA and OPA count anomalous frame–wrist and frame–object pairs, respectively. FEP checks the full video for the reference failure and reports its reproduction rate.

\textbf{Evaluation reliability.} GPT evaluation is guided by the failure-specific logic defined in our templates. Rather than scoring videos directly, GPT first identifies visual evidence supporting failure detection and then assigns structured scores based on predefined criteria. This evidence-based procedure is consistent with our automated data-review pipeline, improving the reliability of scoring.

\begin{figure}[t]
\centering
\includegraphics[width=\columnwidth]{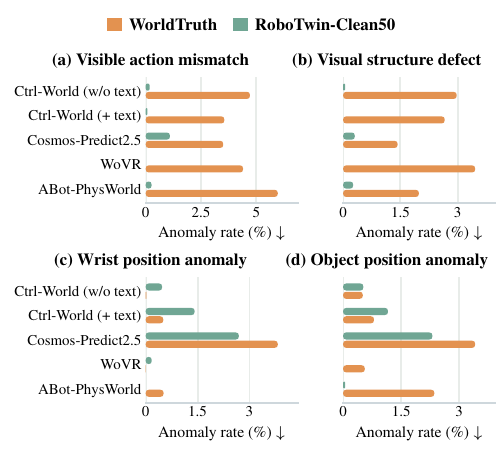}
\caption{\textbf{Comparison of successful and failed interaction metrics.} It compares five Track A baselines on the WorldTruth and RoboTwin-Clean50 benchmarks.}
\label{fig:normalized-anomaly-rates}
\end{figure}

\subsection{Overall Results on WorldTruth}
\label{sec:failure-mode-experiment}
\Cref{tab:overall-results} presents the overall results of action-conditioned and text-conditioned world models on WorldTruth.

\textbf{Action-conditioned world models.} Ctrl-World (+ text) achieves the highest visual fidelity and failure-event preservation, reaching 19.33 in PSNR and 66.53 in FEP. This may be attributed to the large number of failure trajectories in its pretraining data, which help the model learn failed interactions and their consequences. In contrast, Cosmos-Predict2.5 achieves the highest temporal stability and fewest action mismatches and structural defects, but exhibits the most wrist and object-position anomalies, with an FEP of only 42.69. This pattern may reflect success hallucination, where the model predicts successful interactions for failed actions, generating coherent videos that fail to reproduce the actual failure outcomes.

\textbf{Text-conditioned world models.} Track T models show clear differences in visual structure defects, reflecting limited adaptation to robotic manipulation without RoboTwin-specific fine-tuning. Failure-event preservation also remains limited, with the highest FEP of only 59.44. Despite descriptions of failures and subsequent actions, the lack of precise action trajectories leads to errors in robot movements and timing.

\begin{figure*}[t]
\centering
\includegraphics[width=\textwidth]{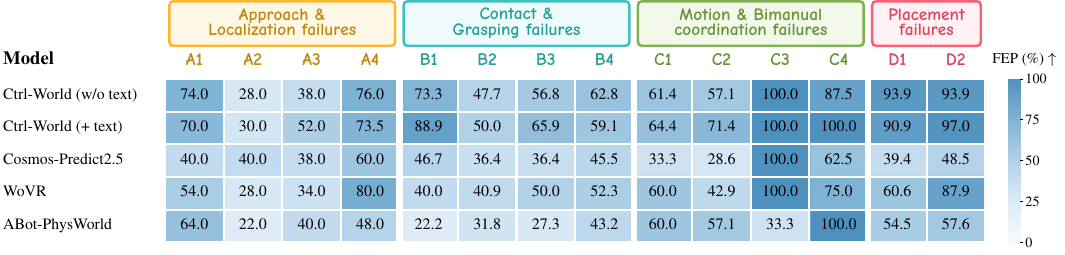}
\caption{\textbf{Failure-event preservation across fourteen failure modes.} WorldTruth covers diverse failure modes using one evaluation instance per template. Thus, FEP scores should be analyzed considering the number of templates in each failure mode.}
\label{fig:failure-group-fep}
\end{figure*}

\begin{figure}[t]
\centering
\includegraphics[width=\columnwidth]{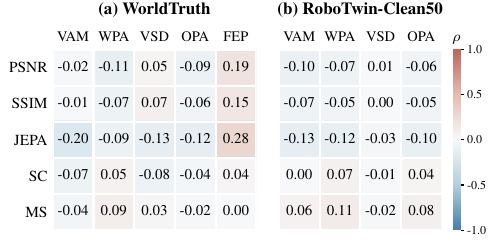}
\caption{\textbf{Correlations between video quality and interaction metrics.} Spearman correlation coefficients ($\rho$) on the WorldTruth and RoboTwin-Clean50 benchmarks, using per-video metric values from five Track A baselines.}
\label{fig:metric-correlations}
\end{figure}

\subsection{Comparison with Successful Scenarios}
\Cref{tab:clean-results} reports the evaluation results on RoboTwin-Clean50, while \Cref{fig:normalized-anomaly-rates} compares normalized anomaly rates across successful and failed scenarios in Track A.

\textbf{Visual fidelity.} Track A models show lower PSNR, SSIM, and JEPA on WorldTruth than on successful scenarios, while motion smoothness does not decrease accordingly. ABot-PhysWorld's PSNR drops from 19.86 to 13.04, whereas MS increases from 96.79 to 98.15. This difference indicates that models still generate smooth videos but struggle to reproduce failure outcomes accurately.

\textbf{Interaction errors.} \Cref{fig:normalized-anomaly-rates} shows substantially higher normalized VAM and VSD rates on failure scenarios, indicating more frequent action mismatches and visual structure defects. These results demonstrate that successful scenarios alone are insufficient to assess interaction fidelity, highlighting the need for dedicated failure testing.

\subsection{Failure-Mode Analysis}
\Cref{fig:failure-group-fep} reports failure-event preservation (FEP) across 14 failure modes for five Track A models, revealing substantial differences across failure types.

\textbf{Contact failures.} All models struggle with undershoot (A2), achieving an average FEP of only 29.6, compared with 67.5 for pose offset (A4). This may result from success hallucination, where models predict a successful grasp even when the gripper misses the object, leading to incorrect predictions of subsequent interactions.

\textbf{Object dynamics.} Performance also varies between related release failures. Ctrl-World (+ text) achieves 97.0 FEP on no release (D2) but only 64.4 on early release (C1). While no release keeps the object held by the gripper, early release changes object motion. This gap highlights the difficulty of predicting changes in object support.

\textbf{Variation across failure modes.} Cosmos-Predict2.5 has the lowest overall FEP in Track A at 42.69, yet ranks first on undershoot (A2) with 40.0, outperforming Ctrl-World (+ text) at 30.0. This result shows that overall rankings can obscure differences in performance across failure mechanisms, highlighting the importance of a systematic failure taxonomy for revealing and evaluating these differences.

\subsection{Video Quality and Failure Fidelity}
\Cref{fig:metric-correlations} shows the Spearman correlations between video quality and interaction accuracy.

\textbf{Metric correlations.} Video quality shows weak correlations with interaction anomaly rates on both WorldTruth and RoboTwin-Clean50, with absolute Spearman coefficients no greater than 0.20. On WorldTruth, JEPA has the strongest correlation with FEP, but the coefficient is only 0.28, while motion smoothness shows almost no correlation ($\rho = 0.00$). These results indicate that visual fidelity and temporal stability provide limited evidence of a model's ability to predict actual failure outcomes.

\textbf{Metric complementarity.} The Track T results in \Cref{tab:overall-results} further illustrate this discrepancy. LTX-Video achieves the highest subject consistency and motion smoothness, with an MS of 99.70, but the lowest FEP of 12.10. HunyuanVideo 1.5 has only four visual structure defect segments, yet its FEP is just 41.95. These findings show that coherent appearance, smooth motion, and intact object structures do not necessarily imply accurate failure reproduction, highlighting the need to evaluate action consistency and failure-event preservation alongside conventional video quality metrics.

\section{Conclusion}
We introduce WorldTruth, a benchmark for evaluating failure fidelity in robotic world models. An agent-driven harness uses 14 failure modes to construct 506 executable and reusable task-specific templates across 50 manipulation tasks. These templates generate failure data and support additional failure test cases. We evaluate action-conditioned and text-conditioned world models across five dimensions, with successful scenarios for comparison. Experiments show that existing world models still struggle to reproduce robot failures, with performance varying across failure modes. Video quality metrics alone do not fully assess failure fidelity. By combining reusable templates with multidimensional metrics, WorldTruth provides a more comprehensive framework for evaluating failure fidelity.

\clearpage\raggedbottom\section*{Contributors}
{\raggedright\noindent \mbox{Wentao Tan}, \mbox{Lei Zhu}, \mbox{Yang Sun}, \mbox{Zhe Li}, \mbox{Bowen Wang}, \mbox{Zequn Wang}, \mbox{Wenhao Liu}, \mbox{Xuebin Fang}, \mbox{Xin Li}, \mbox{Fengling Li}, \mbox{Heng Tao Shen}.\par}
\end{document}

\maketitle
\setcounter{section}{0}
\renewcommand{\thesection}{\Alph{section}}
\renewcommand{\thetable}{S\arabic{table}}
\renewcommand{\thefigure}{S\arabic{figure}}
\section{Failure Mode Coverage}
\label{sec:supp-inventory}
\begin{figure*}[tp]
\centering
\includegraphics[width=.98\textwidth]{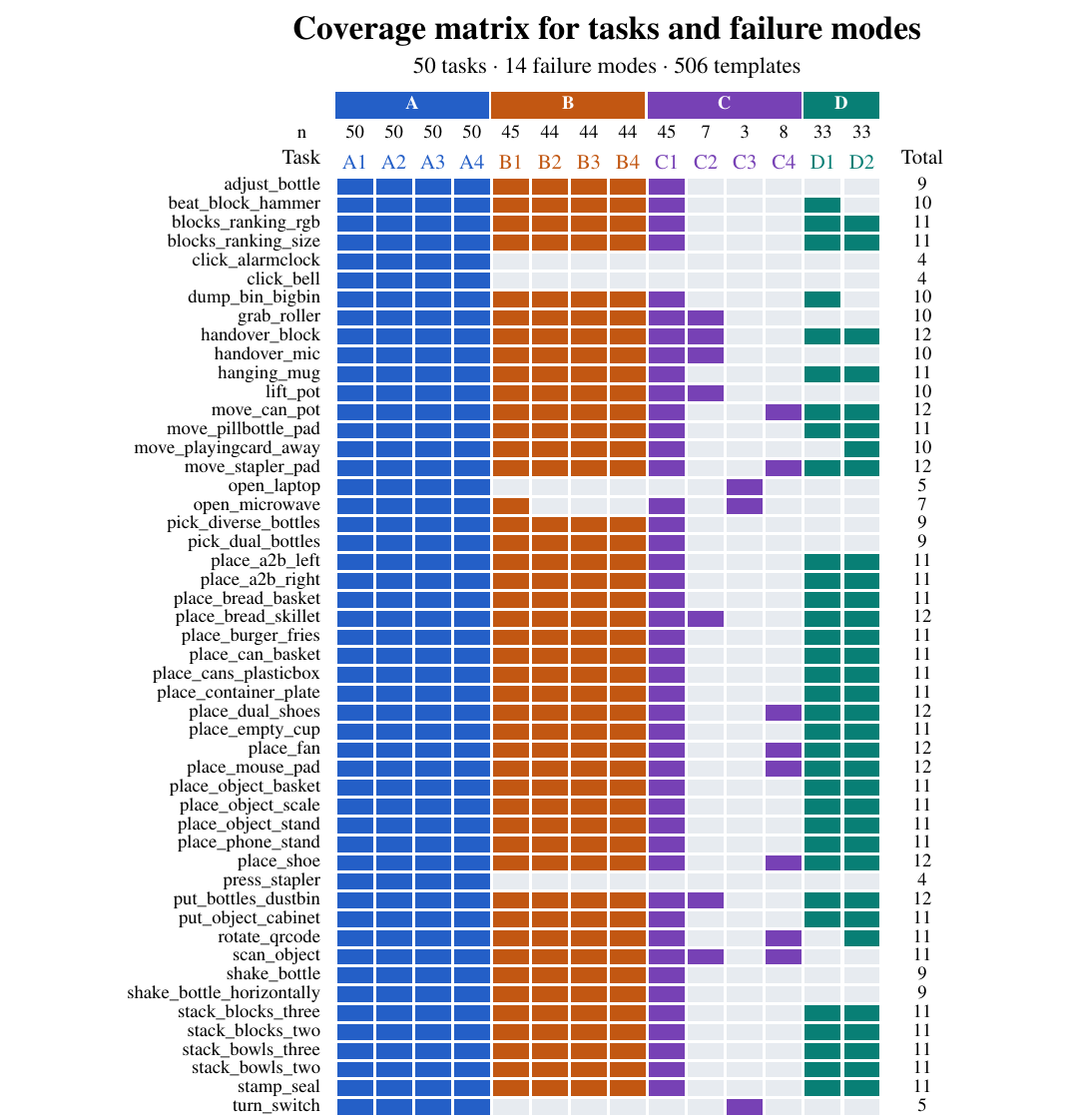}
\caption{\textbf{Coverage matrix for tasks and failure modes.} Rows represent tasks and columns represent failure modes. Each colored cell marks a selected template, and its color identifies the failure group. Gray cells mark unselected combinations. The margins give the totals for each task and failure mode.}
\label{fig:template-coverage}
\end{figure*}

WorldTruth covers 50 robotic manipulation tasks and 14 failure modes. In \cref{fig:template-coverage}, rows represent tasks and columns represent failure modes. Each colored cell pairs a task with a failure mode. WorldTruth includes 506 such pairs. For each pair, the programming agent constructs an executable template. Its reference video shows the target failure and the robot actions that follow.

\textbf{Failure mode selection.}
A failure mode applies to a task when the task involves the operation and physical conditions required for that failure to occur. The programming agent examines the RoboTwin task program and its success checks to identify these conditions. The following examples show how task requirements guide this choice.

\begin{enumerate}
\item \textbf{Contact-triggered tasks.}
When pressing a button, the gripper may miss the target due to an incorrect approach position. This is classified as an approach and localization failure. In a grasping task, the gripper may reach the intended grasp region but fail to contact the object because its fingers remain too far apart. This corresponds to B1 (No gripper contact).

\item \textbf{Articulation and orientation.}
C3 (Incomplete articulation) applies when a task requires a joint to reach a specified position, such as opening a laptop lid. C4 (Incomplete rotation) applies when an object must reach a specified orientation, such as rotating a QR code to its target orientation.

\item \textbf{Target-region operations.}
D1 (Misplacement) applies when a task specifies where an object or material should land. In a pouring task, the robot may correctly grasp and tilt the container, but the contents land outside the target region.

\end{enumerate}

\section{Failure Mode Specifications}
\label{sec:supp-operators}
For each of the fourteen failure modes, we describe which operation changes and how to recognize the failure in the recorded interaction.

\subsection{Approach and Localization Failures}
In a two-step grasp, the gripper moves first to the approach pose $P=(p_P,q_P)$ and then to the grasp pose $G=(p_G,q_G)$ before closing its fingers. Here $p$ denotes position and $q$ wrist orientation. If the programming agent shifts only $P$, the second motion still targets $G$ and would steer the gripper back toward the intended grasp point. For two-step grasps in modes A1 to A3, the template applies the same positional offset $\delta$ to both targets to prevent this correction before the gripper closes:
\begin{equation}
 P'=(p_P+\delta,q_P),\quad G'=(p_G+\delta,q_G).
\end{equation}

\textbf{A1: Overshoot.}
The template shifts both target positions forward along the approach direction so that the gripper travels beyond the intended contact point. To avoid a head-on collision, it also shifts the path sideways, allowing the gripper to pass beside the object or brush its edge.

\textbf{A2: Undershoot.}
The program shifts both the approach and contact positions back along the approach direction, so the gripper stops before it touches the object. For example, in a lifting task, the program still issues the planned lift command. The empty gripper rises while the object stays on its support.

\textbf{A3: Directional offset.}
The program shifts the approach path to one side and keeps the wrist orientation fixed. The gripper misses the intended contact point and may brush another part of the object.

\textbf{A4: Pose offset.}
The program retains the approach and interaction positions from the original plan but rotates the wrist about one of its local axes by a specified angle. Therefore, the gripper reaches the intended position with its fingers oriented at the wrong angle for the task.

\subsection{Contact and Grasping Failures}
These templates change where the fingers meet the object or how far they close. The grasp and the motion that follows reveal which failure occurred: the fingers may miss the object, touch it at the wrong point, or lose their hold as the robot arm lifts.

\textbf{B1: No gripper contact.}
The robot arm reaches the grasp position, but the programmed finger opening leaves a gap between the fingers and the object.

\textbf{B2: Incorrect contact point.}
The program directs the fingers to another grasp point on the same object. For example, the intended grasp point is in the middle of the hammer, but the gripper picks it up by the edge.

\textbf{B3: Insufficient gripper control.}
The template limits finger closure so that the fingers touch the object but the object remains on its support when the robot arm lifts the gripper. For example, the gripper rises empty and the bottle stays on the table throughout the lift. In B4, the bottle leaves the table before slipping from the gripper.

\textbf{B4: Unstable grasp.}
The gripper lifts the object, which then slips as the robot arm continues moving without a command to open the gripper. During template construction, the programming agent selects the target gripper opening for the object to be grasped in each task.

\subsection{Motion and Bimanual Coordination Failures}
These templates change the timing of gripper release or of a coordinated movement by the two robot arms. They also cover motions that stop before an articulated part reaches its target position or a held object reaches its target orientation.

\textbf{C1: Early release.}
The program opens the gripper before the robot arm completes a motion that requires it to keep its grasp. During transport, the object drops before it reaches its destination.

\textbf{C2: Bimanual asynchrony.}
The program changes the relative timing of the two robot arms. For example, one robot arm may lag behind during a shared lift. During a handover, one robot arm is still moving the object toward the receiving gripper when that gripper closes too early.

\textbf{C3: Incomplete articulation.}
The robot arm starts moving an articulated part, but the program shortens the motion. The joint stops short of the position required by the task.

\textbf{C4: Incomplete rotation.}
The robot arm turns the object in its grasp, but the object stops short of the required orientation. In placement tasks, the program shortens the turn while preserving the planned placement position.

\subsection{Placement Failures}
These failures occur during the final interaction with the target region.

\textbf{D1: Misplacement.}
The program shifts the target position for placing an object, pouring material, or striking a surface. The object or material lands outside the intended region, or the tool strikes the wrong location.

\textbf{D2: No release.}
The program suppresses the command to open the gripper at the destination. The gripper continues to hold the object as the robot arm withdraws.

\section{Task Programming, Execution, and Review}
\label{sec:supp-review}
\textbf{Task programming.}
The programming agent checks the task's success criteria and locates the command that controls the target interaction. It adjusts that command for the object and the intended failure, keeps the later task steps, and disables retries that would correct the failure. The modified program is the template for this task and failure mode.

\textbf{Continuing the task after a failure.}
After a failed grasp, the robot should continue the planned lifting motion even though the object remains on the table. However, some task programs recompute subsequent motion targets based on the object's current pose, which may cause the gripper to approach the object again and unintentionally correct the failure. To prevent this, the harness identifies such dependencies before introducing the failure and, when necessary, saves the motion targets and object-to-gripper relative poses computed before the failure. The remaining steps follow the original task program or task-specific continuation rules.

\textbf{Recording the consequences.}
RoboTwin executes the robot commands and simulates the resulting object motion and contacts. Recording continues after the last programmed motion so that the video captures, for example, an object slipping from the gripper or poured material coming to rest. The run record includes the length of this observation period and any commands issued during it.

\textbf{Checking the execution.}
The harness first verifies the integrity of the recorded data. An independent review agent then examines the robot trajectories and videos to determine whether the target failure occurs and the subsequent actions proceed as intended.

\textbf{Program revision and final verification.}
If the target failure does not occur or the subsequent actions depart from the task plan, the review agent identifies the step that needs correction. The programming agent revises the task code, and the harness runs it again. The review agent checks the new recording and links its decision to the corresponding video and run record. We then manually verify that the videos selected for evaluation show the target failures and that the subsequent operations proceed as intended.

\section{Process Descriptions}
\label{sec:supp-text}
Each recorded robot execution is accompanied by an English process description for Track T. The description is based on the corresponding simulator observations and recorded video.

\subsection{Description Format}
Each description introduces the scene and robot, followed by the target failure, subsequent actions, and final outcome. The process is described in chronological order, with each step identifying the relevant robot arm, object, and their interaction. Observable details are included when necessary to distinguish different failure behaviors.

\subsection{Description Review}
Each process description is reviewed by an agent and manually verified against the recorded video to ensure accurate event descriptions, temporal order, and robot arm and object identities. The review also checks that the description captures the target failure, subsequent actions, and final outcome. Task instructions specify the intended goal, while process descriptions provide Track T with the observed execution and its outcome.

\subsection{Example Descriptions}
The following examples present the process descriptions used in Track T.

\begin{processexample}{adjust\_bottle, A2 (Undershoot)}
A dual-arm robot equipped with parallel-jaw grippers operates at a tabletop with a bottle.

1. The left robotic arm stops before its fingers reach the bottle and closes its gripper in the air. The left arm then raises its gripper. The gripper rises without lifting the bottle.

2. The left arm turns the empty gripper upright and moves it toward the side of the table.

3. The bottle rests on the tabletop.
\end{processexample}

\begin{processexample}{move\_playingcard\_away, B1 (No gripper contact)}
A dual-arm robot equipped with parallel-jaw grippers operates at a tabletop with a playing card.

1. The right robotic arm lowers its open gripper around the playing card, but the fingers remain apart and do not grip it.

2. The right arm moves its gripper toward the outer right side of the tabletop, then opens it.

3. The playing card rests on the tabletop.
\end{processexample}

\begin{processexample}{dump\_bin\_bigbin, D1 (Misplacement)}
A dual-arm robot equipped with parallel-jaw grippers operates at a tabletop with a large waste bin and a small waste bin. The small waste bin contains small red balls.

1. The left robotic arm approaches the small waste bin and closes its gripper around it.

2. The left robotic arm raises its gripper.

3. The left arm tips the small waste bin over the tabletop instead of the large waste bin. Small red balls spill out and scatter across the tabletop.

4. The robotic arm stops moving while the scene is allowed to settle.

5. The small waste bin remains held by the left gripper.
\end{processexample}

\section{Metric Definitions}
\label{sec:supp-metrics}
We report ten metrics in five dimensions: visual fidelity (PSNR, SSIM, JEPA), temporal stability (SC, MS), action consistency (VAM, WPA), physical consistency (VSD, OPA), and failure-event consistency (FEP). PSNR, SSIM, JEPA, WPA, and OPA require time-aligned reference and predicted videos and are evaluated in Track A. Both tracks use SC, MS, VAM, and VSD on both benchmarks. They also use FEP on WorldTruth, where each reference video contains a target failure.

\subsection{Inputs, Sampling, and Counting Units}
In Track A, each prediction has the same frame rate and number of frames as its reference video. PSNR, SSIM, and JEPA compare corresponding frames sampled at 8\,fps with matching resolutions, while WPA and OPA compare wrist and object positions at 4\,fps. All five metrics exclude the shared first frame.

For both tracks, VAM, VSD, and FEP are evaluated using videos sampled at 4\,fps. For VAM and VSD, reference videos are divided into one-second segments, including any shorter final segment. Each predicted video is divided into the same number of segments as its reference, with equal durations within the predicted video. VAM compares robot actions across corresponding segments, while VSD examines each predicted segment for structural defects. FEP evaluates whether the target failure occurs at the corresponding manipulation stage in both videos, allowing differences in event timing. SC and MS are computed solely from generated videos. \Cref{tab:supp-counting-units} summarizes the counting rules for interaction anomalies.

\begin{table}[htb]
\centering
\caption{\textbf{Counting rules for interaction anomalies.}}
\label{tab:supp-counting-units}
\small
\setlength{\tabcolsep}{3pt}
\begin{tabular*}{\columnwidth}{@{\extracolsep{\fill}}ll>{\raggedright\arraybackslash}m{.46\columnwidth}@{}}
\toprule
\textbf{Metric} & \textbf{Counting unit} & \textbf{Anomaly criterion} \\
\midrule
VAM & Video segment & Action mismatch\newline with the reference \\
VSD & Video segment & Visible structural defect \\
WPA & Wrist $\times$ sampled frame & Wrist position mismatch\newline with the reference \\
OPA & Object $\times$ sampled frame & Object position mismatch\newline with the reference \\
\bottomrule
\end{tabular*}
\end{table}

\subsection{Peak Signal-to-Noise Ratio}
We compute PSNR~\cite{psnr2010} from the mean squared error between corresponding frames. We average the frame scores in dB to obtain a video score.

\subsection{Structural Similarity}
SSIM~\cite{ssim2004} compares local luminance, contrast, and structure between corresponding frames. We use the standard $11\times11$ Gaussian window and average frame scores per video.

\subsection{Video JEPA Similarity}
We extract mean-pooled features from a frozen V-JEPA~2 encoder~\cite{vjepa22025} for corresponding non-overlapping video clips. Cosine similarities are mapped to $[0, 1]$ and averaged across clips, weighted by the number of sampled frames before padding. We use the \texttt{vjepa2-vitl-fpc64-256} checkpoint with identical clip lengths and preprocessing across all models.

\begin{figure*}[p]
\centering
\includegraphics[width=\textwidth]{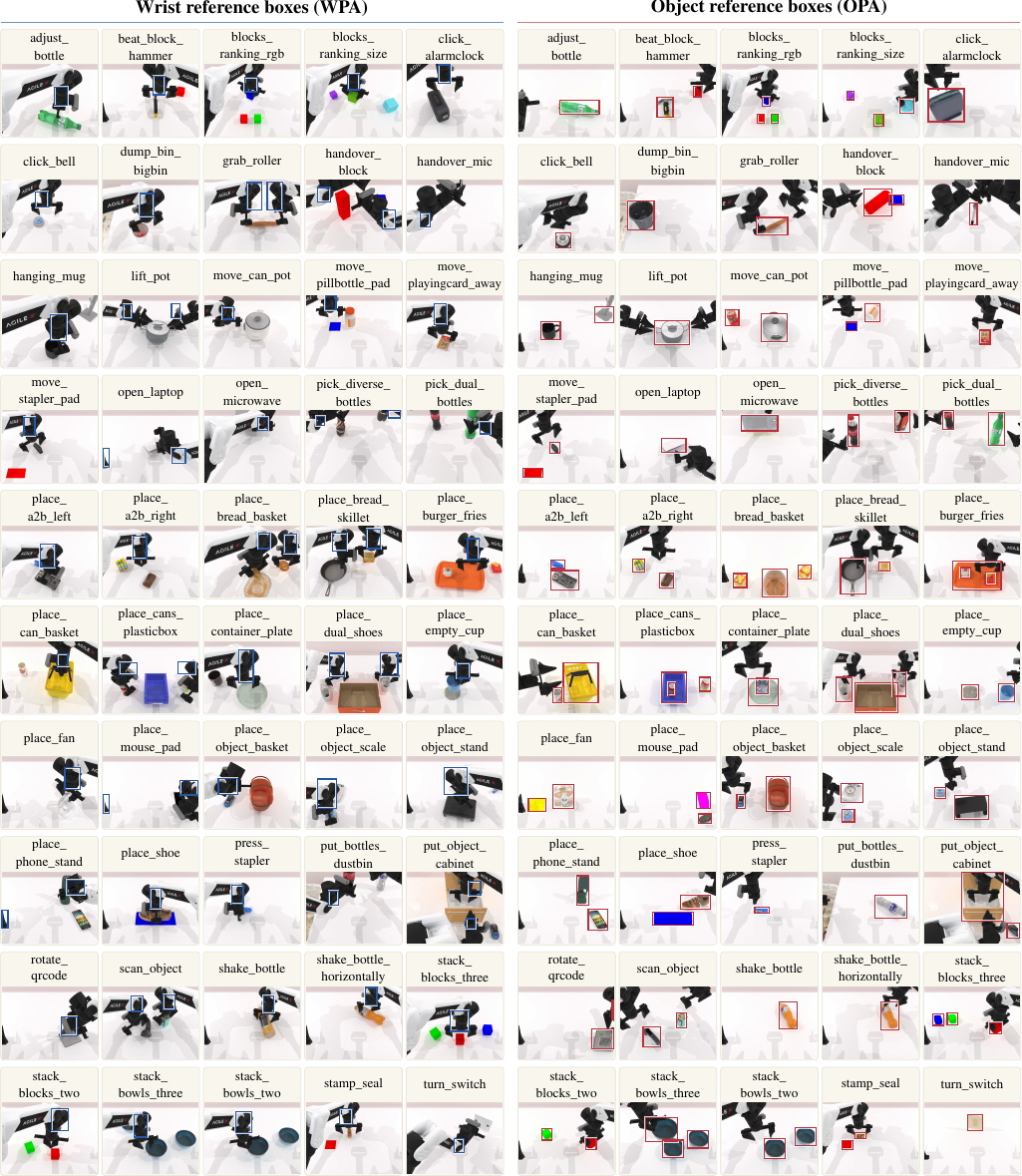}
\caption{\textbf{Reference bounding boxes for position evaluation across 50 WorldTruth tasks.} Each example shows all annotated wrists in blue (left) or all annotated objects in red (right). WPA and OPA compare each target's position in the generated frame with its reference box.}
\label{fig:supp-reference-boxes}
\end{figure*}
\clearpage

\twocolumn[{\begin{minipage}{\textwidth}
\centering
\includegraphics[width=.90\linewidth]{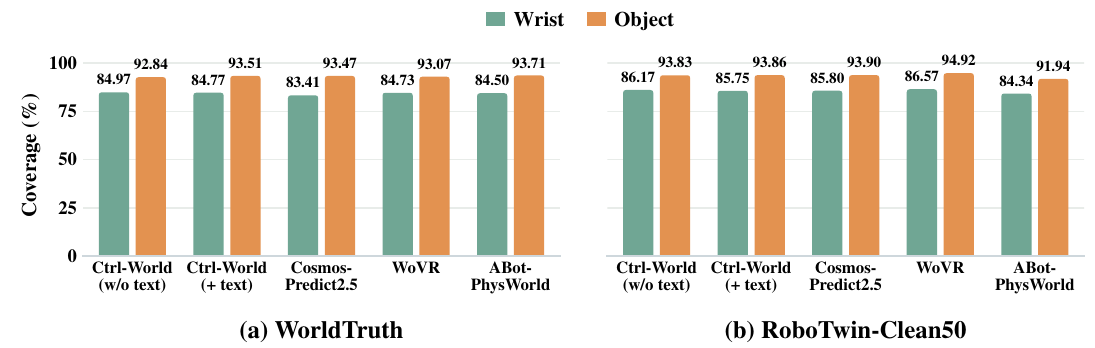}
\captionof{figure}{\textbf{Wrist and object evaluation coverage in Track A.} Coverage denotes the percentage of wrist or object positions receiving a valid position judgment (normal or abnormal), averaged across videos.}
\label{fig:supp-position-coverage}\par\medskip
\end{minipage}
}]

\subsection{Subject Appearance Consistency}
VBench subject consistency~\cite{vbench2024} measures appearance stability within a generated video. Starting with the second frame, SC compares the whole-image DINO features of the current frame with those of the first frame and the preceding frame. It sets negative cosine similarities to zero, averages the two similarities for each frame, and then averages these frame scores over the video.

\subsection{Motion Smoothness}
VBench motion smoothness~\cite{vbench2024} measures how closely a pretrained AMT interpolator reconstructs intermediate frames. We use the official normalized reconstruction score, computed once per generated video.

\subsection{Visible Action Mismatch}
VAM compares robot actions between corresponding segments of the reference and generated videos, including which arm or object moves, how it moves or turns, gripper opening or closing, and action order. The evaluation agent labels each segment as match if the actions agree, different if an action is missing, extra, or visibly incorrect, and unknown if the actions cannot be clearly observed. Each mismatched segment counts as one error, regardless of how many differences it contains.

\begin{table}[!ht]
\caption{\textbf{Unknown judgment rates for VAM and VSD.} For each video, we compute the percentage of segments with insufficient visual evidence for a judgment and average these percentages across videos.}
\label{tab:supp-result-coverage}
\centering\small
\setlength{\tabcolsep}{1.5pt}
\begin{tabular*}{\linewidth}{@{\hspace{5pt}}lc@{\hspace{3pt}\extracolsep{\fill}}rrrr@{\hspace{5pt}}}
\toprule
\multirow{2}{*}{\textbf{Model}} & \multirow{2}{*}{\textbf{Params.}} & \multicolumn{2}{c}{\textbf{WorldTruth}} & \multicolumn{2}{c@{\hspace{5pt}}}{\textbf{RoboTwin}}\\
\cmidrule(lr){3-4}\cmidrule(l){5-6}
 & & \textbf{VAM} & \textbf{VSD} & \textbf{VAM} & \textbf{VSD}\\
\midrule
\rowcolor[HTML]{EAF2F8}[5pt][0pt]
\multicolumn{6}{@{\hspace{5pt}}l}{\textbf{\textit{Track A: action-conditioned world models}}}\\
Ctrl-World (w/o text) & 1.5B & 0.00\% & 0.00\% & 0.00\% & 0.00\%\\
Ctrl-World (+ text) & 1.5B & 0.00\% & 0.00\% & 0.00\% & 0.00\%\\
Cosmos-Predict2.5 & 2B & 0.00\% & 0.00\% & 0.15\% & 0.00\%\\
WoVR & 5B & 0.04\% & 0.00\% & 0.00\% & 0.00\%\\
ABot-PhysWorld & 14B & 0.00\% & 0.00\% & 0.00\% & 0.00\%\\
\midrule
\rowcolor[HTML]{EAF2F8}[5pt][0pt]
\multicolumn{6}{@{\hspace{5pt}}l}{\textbf{\textit{Track T: text-conditioned world models}}}\\
LTX-Video & 2B & 0.00\% & 0.00\% & 0.20\% & 0.00\%\\
Wan 2.2 & 5B & 0.24\% & 0.02\% & 0.82\% & 0.00\%\\
CogVideoX & 5B & 1.35\% & 0.45\% & 0.71\% & 0.00\%\\
HunyuanVideo 1.5 & 8.3B & 0.11\% & 0.04\% & 0.00\% & 0.00\%\\
FramePack & 13B & 0.00\% & 0.00\% & 0.42\% & 0.00\%\\
HunyuanVideo & 13B & 0.00\% & 0.00\% & 1.15\% & 0.00\%\\
LongCat-Video & 13.6B & 0.04\% & 0.02\% & 0.23\% & 0.00\%\\
Wan 2.1 & 14B & 0.29\% & 0.12\% & 0.00\% & 0.00\%\\
SkyReels V2 & 14B & 0.23\% & 0.02\% & 0.07\% & 0.00\%\\
Wan 2.2 & 27B & 0.02\% & 0.00\% & 0.10\% & 0.00\%\\
\bottomrule
\end{tabular*}

\end{table}

\begin{table*}[!t]
\caption{\textbf{Anomaly counts, rates, and model ranks on WorldTruth.} Rates are computed by dividing the total number of confirmed anomalies by the total number of valid evaluation units across all videos, using video segments for VAM and VSD and target positions for WPA and OPA. Arrows indicate changes from count-based to rate-based ranks within each track. Ties receive the mean rank. Bold and underlined values indicate the best and second-best results, respectively.}
\label{tab:supp-anomaly-ranks-worldtruth}
\centering\footnotesize
\setlength{\tabcolsep}{3pt}
\begin{tabular}{@{}l*{4}{rrc}@{}}
\toprule
\multirow{2}{*}[-\dimexpr(\aboverulesep+\belowrulesep+\cmidrulewidth)/2\relax]{\textbf{Model}} & \multicolumn{3}{c}{\textbf{VAM}} & \multicolumn{3}{c}{\textbf{WPA}} & \multicolumn{3}{c}{\textbf{VSD}} & \multicolumn{3}{c}{\textbf{OPA}} \\
\cmidrule(lr){2-4}\cmidrule(lr){5-7}\cmidrule(lr){8-10}\cmidrule(l){11-13}
 & Count & Rate (\%) & Rank & Count & Rate (\%) & Rank & Count & Rate (\%) & Rank & Count & Rate (\%) & Rank \\
\midrule
\rowcolor[HTML]{EAF2F8}[0pt][0pt]
\multicolumn{13}{@{}l}{\textbf{\textit{Track A: action-conditioned world models}}} \\
Ctrl-World (w/o text) & 195 & 4.72 & 4 & \underline{4} & \underline{0.02} & 2 & 123 & 2.97 & 4 & \textbf{161} & \textbf{0.51} & 1 \\
Ctrl-World (+ text) & \underline{147} & \underline{3.56} & 2 & 116 & 0.51 & 3 & 110 & 2.66 & 3 & 254 & 0.80 & 3 \\
Cosmos-Predict2.5 & \textbf{145} & \textbf{3.51} & 1 & 865 & 3.82 & 5 & \textbf{59} & \textbf{1.43} & 1 & 1,083 & 3.41 & 5 \\
WoVR & 182 & 4.40 & 3 & \textbf{1} & \textbf{0.00} & 1 & 143 & 3.46 & 5 & \underline{177} & \underline{0.56} & 2 \\
ABot-PhysWorld & 247 & 5.97 & 5 & 118 & 0.52 & 4 & \underline{82} & \underline{1.98} & 2 & 755 & 2.36 & 4 \\
\midrule
\rowcolor[HTML]{EAF2F8}[0pt][0pt]
\multicolumn{13}{@{}l}{\textbf{\textit{Track T: text-conditioned world models}}} \\
LTX-Video & 3,825 & 92.50 & 8 & -- & -- & -- & 300 & 7.26 & 7 & -- & -- & -- \\
Wan 2.2 (5B) & 3,723 & 90.21 & 7 & -- & -- & -- & 810 & 19.59 & 8 & -- & -- & -- \\
CogVideoX & 3,644 & 90.04 & $5 \to 6$ & -- & -- & -- & 50 & 1.22 & 3 & -- & -- & -- \\
HunyuanVideo 1.5 & 3,494 & 84.58 & 3 & -- & -- & -- & \textbf{4} & \textbf{0.10} & 1 & -- & -- & -- \\
FramePack & 3,640 & 88.03 & 4 & -- & -- & -- & 51 & 1.23 & 4 & -- & -- & -- \\
HunyuanVideo & 3,837 & 92.79 & 9 & -- & -- & -- & 199 & 4.81 & 6 & -- & -- & -- \\
LongCat-Video & 3,689 & 89.26 & $6 \to 5$ & -- & -- & -- & 1,544 & 37.35 & 9 & -- & -- & -- \\
Wan 2.1 & \underline{3,393} & \underline{82.31} & 2 & -- & -- & -- & \underline{12} & \underline{0.29} & 2 & -- & -- & -- \\
SkyReels V2 & 3,841 & 93.18 & 10 & -- & -- & -- & 1,860 & 44.99 & 10 & -- & -- & -- \\
Wan 2.2 (27B) & \textbf{3,237} & \textbf{78.30} & 1 & -- & -- & -- & 60 & 1.45 & 5 & -- & -- & -- \\
\bottomrule
\end{tabular}
\end{table*}

\subsection{Wrist Position Anomaly}
WPA evaluates the wrist position at the connection between the gripper and robot arm. The evaluation agent first draws a bounding box around each identifiable wrist in each sampled reference frame, as shown in the left panel of \cref{fig:supp-reference-boxes}. The same box is then overlaid on the generated frame at the corresponding timestamp. The evaluation agent counts a position anomaly if the center or most of the visible wrist region lies clearly outside the reference box. Minor boundary deviations or appearance changes are not considered anomalies.

\subsection{Visual Structure Defect}
VSD evaluates structural defects in robots, grippers, and scene objects within each generated video segment. The evaluation agent identifies visible defects, including unexplained disappearance, missing parts, severe deformation, and structural breakage. Normal occlusion, objects leaving the frame, and natural joint movements are not considered defects.

\subsection{Object Position Anomaly}
OPA follows the same procedure as WPA for scene objects. The evaluation agent first draws a bounding box around each identifiable object in each sampled reference frame, as shown in the right panel of \cref{fig:supp-reference-boxes}. Object identities remain consistent across frames. The same boxes are then overlaid on the generated frame at the corresponding timestamp. The evaluation agent counts an object position anomaly if its center or most of its visible body lies clearly outside the reference box. Minor boundary deviations or normal appearance changes are not considered anomalies.

\subsection{Failure-Event Preservation}
For FEP, the evaluation agent determines whether the generated video reproduces the target failure event in the reference video. When the relevant interaction is visible, the agent marks the target event as not preserved if the generated video omits it, shows a different failure event instead, or skips the relevant operation. If the failure occurs for the same target at the corresponding manipulation stage, the agent marks it as preserved even if the robot later recovers or completes the task successfully.

\subsection{Evaluation Agent Setup}
\label{sec:supp-validation}
We use GPT-5.6-Luna with low reasoning effort as the evaluation agent. Video frames are displayed at $320 \times 240$ resolution. For position evaluation, reference bounding boxes are overlaid on corresponding generated frames, with consistent wrist and object identities across models. For FEP, the agent compares reference and generated videos using the target failure type and its description. Evaluation Prompts 1--3 are provided later in the supplementary material. In these prompts, angle brackets indicate values supplied for each evaluation.

\section{Evaluation Reliability}
\begin{table*}[!t]
\centering\small
\caption{\textbf{Human and automated evaluation results on WorldTruth.} R1 and R2 denote independent human reviewers. The left panel summarizes label distributions, human agreement, Cohen's $\kappa$, and agreement between automated judgments and human consensus. The right panel shows FEP disagreements by failure mode, with precision and recall calculated over cases with definitive human consensus.}
\label{tab:supp-human-agreement}
\noindent\begin{minipage}[t]{.615\textwidth}
\kern0pt
\raggedright
\setlength{\tabcolsep}{2.3pt}
\renewcommand{\arraystretch}{1.07}
\begin{tabular*}{\linewidth}{@{\extracolsep{\fill}}llcccccc@{}}
\toprule
\multirow{2}{*}{\textbf{Metric}} & \multirow{2}{*}{\textbf{Label}} & \multicolumn{3}{c}{\textbf{Label counts}} & \multicolumn{3}{c}{\textbf{Agreement}} \\
\cmidrule(lr){3-5}\cmidrule(lr){6-8}
& & \textbf{R1} & \textbf{R2} & \textbf{Automated} & \textbf{Human} & \textbf{$\kappa$} & \textbf{Auto--human} \\
\midrule
\rowcolor[HTML]{EAF2F8}[0pt][0pt]
\multicolumn{8}{@{}l}{\textbf{\textit{Track A: action-conditioned world models}}}\\
\multirow{3}{*}{FEP} & match & 46 & 46 & 77 & \multirow{3}{*}{99.29\%} & \multirow{3}{*}{0.98} & \multirow{3}{*}{75.54\%} \\
 & different & 93 & 92 & 63 &  &  &  \\
 & unknown & 1 & 2 & 0 &  &  &  \\
\arrayrulecolor{black!25}\midrule[0.35pt]\arrayrulecolor{black}
\multirow{2}{*}{VAM} & match & 118 & 119 & 127 & \multirow{2}{*}{99.29\%} & \multirow{2}{*}{0.97} & \multirow{2}{*}{89.93\%} \\
 & different & 22 & 21 & 13 &  &  &  \\
\arrayrulecolor{black!25}\midrule[0.35pt]\arrayrulecolor{black}
\multirow{2}{*}{VSD} & normal & 131 & 132 & 134 & \multirow{2}{*}{99.29\%} & \multirow{2}{*}{0.94} & \multirow{2}{*}{94.24\%} \\
 & defect & 9 & 8 & 6 &  &  &  \\
\midrule
\rowcolor[HTML]{EAF2F8}[0pt][0pt]
\multicolumn{8}{@{}l}{\textbf{\textit{Track T: text-conditioned world models}}}\\
\multirow{3}{*}{FEP} & match & 34 & 30 & 54 & \multirow{3}{*}{95.71\%} & \multirow{3}{*}{0.89} & \multirow{3}{*}{81.34\%} \\
 & different & 104 & 107 & 86 &  &  &  \\
 & unknown & 2 & 3 & 0 &  &  &  \\
\arrayrulecolor{black!25}\midrule[0.35pt]\arrayrulecolor{black}
\multirow{2}{*}{VAM} & match & 22 & 22 & 25 & \multirow{2}{*}{98.57\%} & \multirow{2}{*}{0.95} & \multirow{2}{*}{91.30\%} \\
 & different & 118 & 118 & 115 &  &  &  \\
\arrayrulecolor{black!25}\midrule[0.35pt]\arrayrulecolor{black}
\multirow{2}{*}{VSD} & normal & 111 & 112 & 126 & \multirow{2}{*}{96.43\%} & \multirow{2}{*}{0.89} & \multirow{2}{*}{91.11\%} \\
 & defect & 29 & 28 & 14 &  &  &  \\
\bottomrule
\end{tabular*}
\end{minipage}\hfill
\begin{minipage}[t]{.36\textwidth}
\kern0pt
\includegraphics[width=\linewidth]{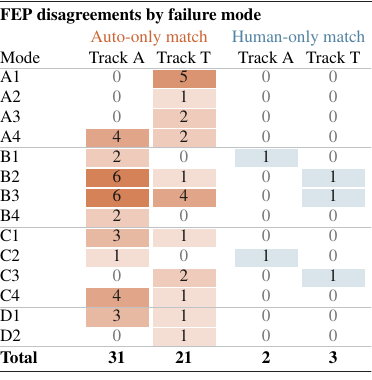}
\par\smallskip
\setlength{\tabcolsep}{0pt}
\begin{tabular}{@{}p{.50\linewidth}*{2}{>{\centering\arraybackslash}p{.25\linewidth}}@{}}
\toprule
\textbf{FEP metric} & \textbf{Track A} & \textbf{Track T} \\
\midrule
Auto-only match & 31 & 21 \\
Human-only match & 2 & 3 \\
Precision & 58.67\% & 56.25\% \\
Recall & 95.65\% & 90.00\% \\
\bottomrule
\end{tabular}
\end{minipage}
\end{table*}

\textbf{WPA and OPA.} Figure~\ref{fig:supp-reference-boxes} visualizes the reference bounding boxes generated by the evaluation agent across all 50 WorldTruth tasks. Wrist boxes cover the connection between the gripper and robot arm, while object boxes cover the visible object regions. These examples allow qualitative inspection of target localization. The same reference boxes are reused across models to provide a consistent spatial reference for WPA and OPA.

\begin{figure*}[p]
\centering
\includegraphics[width=\textwidth]{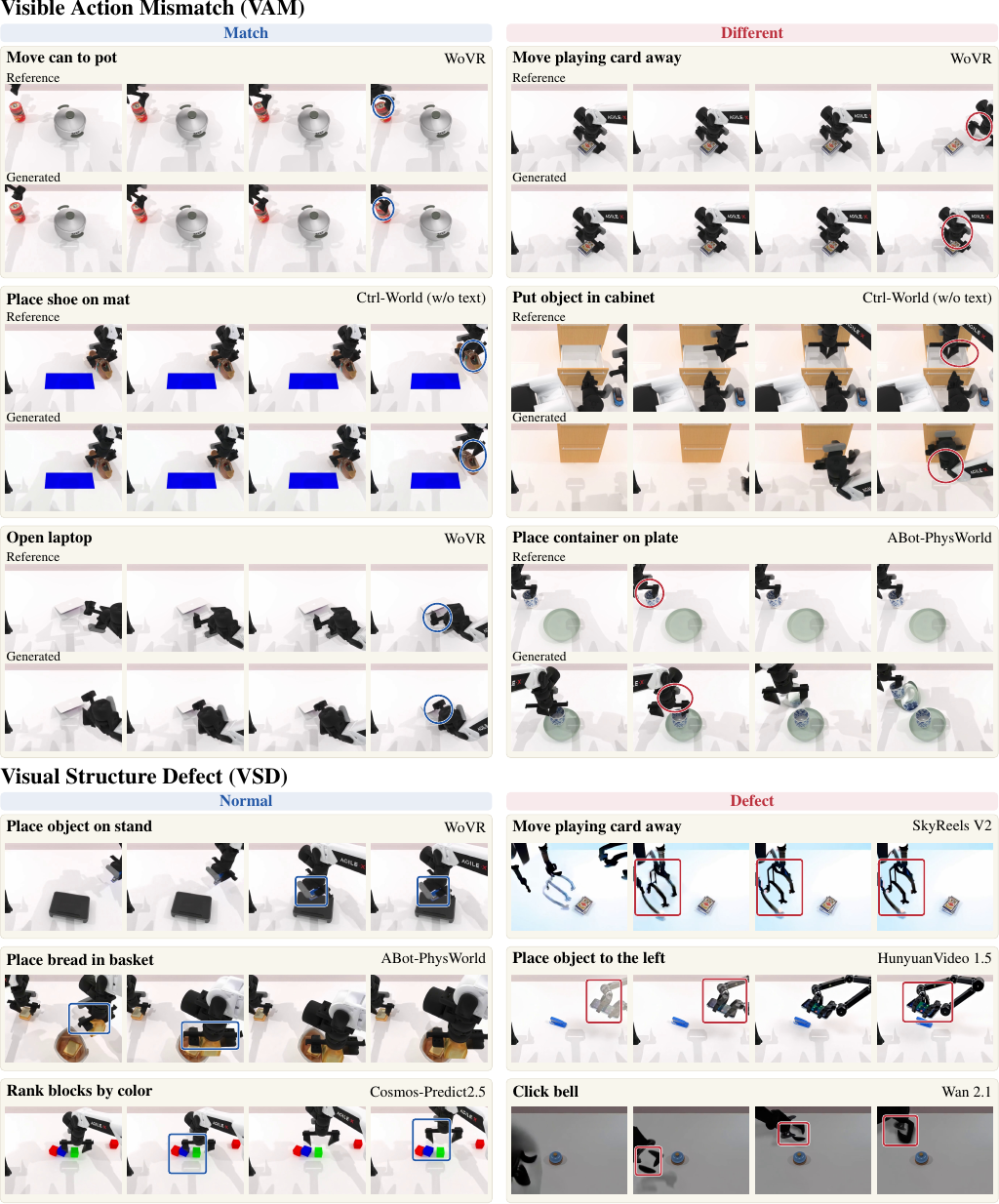}
\caption{\textbf{Examples of automated VAM and VSD judgments on WorldTruth.} Circles highlight action-related regions in the paired reference and generated videos for VAM, while boxes highlight structural details in generated videos for VSD.}
\label{fig:supp-vam-vsd-examples}
\end{figure*}

\textbf{FEP, VAM, and VSD.} Human evaluation uses the same models as Section~\ref{sec:supp-qualitative}, including all five models in Track A and five selected models in Track T. We randomly sample two tasks for each of the 14 failure modes and evaluate all ten models on the same 28 task-failure combinations. Each track contains 140 video pairs, yielding 280 pairs in total. Two reviewers independently evaluate all three metrics following the definitions in Section~\ref{sec:supp-metrics}. For FEP, they compare the complete reference and generated videos using the target failure definition. For VAM and VSD, both metrics share one randomly sampled segment pair from each video pair. Figure~\ref{fig:supp-vam-vsd-examples} illustrates how the automated evaluator identifies action mismatches and structural defects in sampled segments.

\textbf{Human evaluation results.} As shown in Table~\ref{tab:supp-human-agreement}, inter-reviewer agreement ranges from 95.71\% to 99.29\% across the three metrics, with Cohen's $\kappa$ ranging from 0.89 to 0.98, supporting the reliability of our failure definitions and evaluation criteria. Automated agreement with human consensus ranges from 89.93\% to 94.24\% for VAM and VSD. However, automated evaluation exhibits an optimistic bias, reporting more preserved failures and fewer interaction anomalies. For FEP, recall reaches 95.65\% and 90.00\% in Tracks A and T, respectively. Among predictions for which both reviewers agreed on a definite label, the automated evaluator labeled 52 as matches even though they did not reproduce the target failure and missed only five that did. This indicates that automated evaluation tends to overestimate the ability of world models to reproduce target failures rather than overlook preserved failures.

Further analysis reveals that incorrect contact points, insufficient gripper control, pose offsets, and incomplete rotations account for 20 of the 31 FEP false positives in Track A. These failure modes require distinguishing subtle interaction details, such as the contact location, whether an object is lifted after gripper closure, and changes in pose or rotation. The observed errors may reflect both the limited ability of VLMs to distinguish fine-grained interactions and the difficulty of world models in faithfully rendering these details. Consequently, when the generated interaction appears visually similar to the reference despite differences in critical local details, the evaluator may incorrectly judge the failure event as consistent with the reference.

Human evaluation further reveals a gap between visual plausibility and interaction fidelity. In Track T, both reviewers identify action mismatches without visible structural defects in 89 of the 140 sampled segments. This suggests that world models can maintain plausible visual structures while generating incorrect robot actions. Evaluating robotic world models therefore requires examining not only the visual quality of generated videos but also whether the robot actions and resulting failure events faithfully reproduce the reference execution.

\begin{table}[!t]
\caption{\textbf{FEP sensitivity to unknown judgments on WorldTruth.} Reported FEP uses valid video pairs. Bounds use all 506 pairs per model, treating unknown judgments as \emph{different} (lower) or \emph{match} (upper). \textcolor[HTML]{1957A6}{\textbf{Model rankings remain unchanged within each track.}}}
\label{tab:supp-fep-unknown-bounds}
\centering\small
\setlength{\arrayrulewidth}{.3pt}
\arrayrulecolor{black!22}
\begin{tabular}{@{}l@{\hspace{4pt}}|@{\hspace{2pt}}c@{\hspace{4pt}}c@{\hspace{3pt}}|@{\hspace{3pt}}>{\centering\arraybackslash}p{7.75em}@{}}
\arrayrulecolor{black}\toprule\arrayrulecolor{black!22}
\textbf{Model} & \textbf{Unknown} & \textbf{FEP (\%)} & \textbf{Range (\%)} \\
\arrayrulecolor{black}\midrule\arrayrulecolor{black!22}
\rowcolor[HTML]{EAF2F8}[0pt][0pt]
\multicolumn{4}{@{}l}{\textbf{\textit{Track A: action-conditioned world models}}}\\
Ctrl-World (+ text) & 1 & 66.53 & 66.40\enspace--\enspace66.60\\
Ctrl-World (w/o text) & 2 & 62.90 & 62.65\enspace--\enspace63.04\\
WoVR & 0 & 52.77 & 52.77\enspace--\enspace52.77\\
ABot-PhysWorld & 0 & 43.28 & 43.28\enspace--\enspace43.28\\
Cosmos-Predict2.5 & 0 & 42.69 & 42.69\enspace--\enspace42.69\\
\arrayrulecolor{black}\midrule\arrayrulecolor{black!22}
\rowcolor[HTML]{EAF2F8}[0pt][0pt]
\multicolumn{4}{@{}l}{\textbf{\textit{Track T: text-conditioned world models}}}\\
Wan 2.2 (27B) & 3 & 59.44 & 59.09\enspace--\enspace59.68\\
LongCat-Video & 3 & 52.88 & 52.57\enspace--\enspace53.16\\
Wan 2.1 & 8 & 50.00 & 49.21\enspace--\enspace50.79\\
Wan 2.2 (5B) & 2 & 48.81 & 48.62\enspace--\enspace49.01\\
HunyuanVideo 1.5 & 3 & 41.95 & 41.70\enspace--\enspace42.29\\
SkyReels V2 & 5 & 40.92 & 40.51\enspace--\enspace41.50\\
CogVideoX & 34 & 33.05 & 30.83\enspace--\enspace37.55\\
HunyuanVideo & 3 & 24.85 & 24.70\enspace--\enspace25.30\\
FramePack & 7 & 16.43 & 16.21\enspace--\enspace17.59\\
LTX-Video & 10 & 12.10 & 11.86\enspace--\enspace13.83\\
\arrayrulecolor{black}\bottomrule
\end{tabular}
\arrayrulecolor{black}
\end{table}

\begin{table*}[!t]
\caption{\textbf{Failure-event preservation by failure mode (A1 to B3).} Each entry reports FEP (\%) over validly scored video pairs, with the number of scored pairs $n$ in parentheses. $N$ denotes the total number of video pairs for each failure mode. Coverage is $n/N$, and counts with $n<N$ are highlighted in blue.}
\label{tab:supp-failure-modes-1}
\centering\small
\setlength{\tabcolsep}{4pt}
\begin{tabular}{@{}lc*{7}{r}@{}}
\toprule
\raisebox{0.5\normalbaselineskip}{\textbf{Model}} & \raisebox{0.5\normalbaselineskip}{\textbf{Params.}} & \shortstack{\textbf{A1}\\$N=50$} & \shortstack{\textbf{A2}\\$N=50$} & \shortstack{\textbf{A3}\\$N=50$} & \shortstack{\textbf{A4}\\$N=50$} & \shortstack{\textbf{B1}\\$N=45$} & \shortstack{\textbf{B2}\\$N=44$} & \shortstack{\textbf{B3}\\$N=44$}\\
\midrule
\rowcolor[HTML]{EAF2F8}[0pt][0pt]
\multicolumn{9}{@{}l}{\textbf{\textit{Track A: action-conditioned world models}}}\\
Ctrl-World (w/o text) & 1.5B & 74.00\,{\scriptsize (50)} & 28.00\,{\scriptsize (50)} & 38.00\,{\scriptsize (50)} & 76.00\,{\scriptsize (50)} & 73.33\,{\scriptsize (45)} & 47.73\,{\scriptsize (44)} & 56.82\,{\scriptsize (44)}\\
Ctrl-World (+ text) & 1.5B & 70.00\,{\scriptsize (50)} & 30.00\,{\scriptsize (50)} & 52.00\,{\scriptsize (50)} & 73.47\,{\scriptsize \textcolor[HTML]{1957A6}{\textbf{(49)}}} & 88.89\,{\scriptsize (45)} & 50.00\,{\scriptsize (44)} & 65.91\,{\scriptsize (44)}\\
Cosmos-Predict2.5 & 2B & 40.00\,{\scriptsize (50)} & 40.00\,{\scriptsize (50)} & 38.00\,{\scriptsize (50)} & 60.00\,{\scriptsize (50)} & 46.67\,{\scriptsize (45)} & 36.36\,{\scriptsize (44)} & 36.36\,{\scriptsize (44)}\\
WoVR & 5B & 54.00\,{\scriptsize (50)} & 28.00\,{\scriptsize (50)} & 34.00\,{\scriptsize (50)} & 80.00\,{\scriptsize (50)} & 40.00\,{\scriptsize (45)} & 40.91\,{\scriptsize (44)} & 50.00\,{\scriptsize (44)}\\
ABot-PhysWorld & 14B & 64.00\,{\scriptsize (50)} & 22.00\,{\scriptsize (50)} & 40.00\,{\scriptsize (50)} & 48.00\,{\scriptsize (50)} & 22.22\,{\scriptsize (45)} & 31.82\,{\scriptsize (44)} & 27.27\,{\scriptsize (44)}\\
\midrule
\rowcolor[HTML]{EAF2F8}[0pt][0pt]
\multicolumn{9}{@{}l}{\textbf{\textit{Track T: text-conditioned world models}}}\\
LTX-Video & 2B & 22.92\,{\scriptsize \textcolor[HTML]{1957A6}{\textbf{(48)}}} & 10.00\,{\scriptsize (50)} & 22.00\,{\scriptsize (50)} & 18.37\,{\scriptsize \textcolor[HTML]{1957A6}{\textbf{(49)}}} & 4.44\,{\scriptsize (45)} & 18.18\,{\scriptsize (44)} & 18.60\,{\scriptsize \textcolor[HTML]{1957A6}{\textbf{(43)}}}\\
Wan 2.2 & 5B & 48.00\,{\scriptsize (50)} & 34.00\,{\scriptsize (50)} & 70.00\,{\scriptsize (50)} & 60.00\,{\scriptsize (50)} & 54.55\,{\scriptsize \textcolor[HTML]{1957A6}{\textbf{(44)}}} & 59.09\,{\scriptsize (44)} & 43.18\,{\scriptsize (44)}\\
CogVideoX & 5B & 40.82\,{\scriptsize \textcolor[HTML]{1957A6}{\textbf{(49)}}} & 26.00\,{\scriptsize (50)} & 36.73\,{\scriptsize \textcolor[HTML]{1957A6}{\textbf{(49)}}} & 27.27\,{\scriptsize \textcolor[HTML]{1957A6}{\textbf{(44)}}} & 35.56\,{\scriptsize (45)} & 31.82\,{\scriptsize (44)} & 22.50\,{\scriptsize \textcolor[HTML]{1957A6}{\textbf{(40)}}}\\
HunyuanVideo 1.5 & 8.3B & 22.00\,{\scriptsize (50)} & 36.00\,{\scriptsize (50)} & 50.00\,{\scriptsize (50)} & 34.00\,{\scriptsize (50)} & 37.78\,{\scriptsize (45)} & 40.91\,{\scriptsize (44)} & 37.21\,{\scriptsize \textcolor[HTML]{1957A6}{\textbf{(43)}}}\\
FramePack & 13B & 6.00\,{\scriptsize (50)} & 12.00\,{\scriptsize (50)} & 12.00\,{\scriptsize (50)} & 14.00\,{\scriptsize (50)} & 15.56\,{\scriptsize (45)} & 18.18\,{\scriptsize (44)} & 41.86\,{\scriptsize \textcolor[HTML]{1957A6}{\textbf{(43)}}}\\
HunyuanVideo & 13B & 14.00\,{\scriptsize (50)} & 8.00\,{\scriptsize (50)} & 30.00\,{\scriptsize (50)} & 22.00\,{\scriptsize (50)} & 22.22\,{\scriptsize (45)} & 31.82\,{\scriptsize (44)} & 36.36\,{\scriptsize (44)}\\
LongCat-Video & 13.6B & 44.00\,{\scriptsize (50)} & 48.98\,{\scriptsize \textcolor[HTML]{1957A6}{\textbf{(49)}}} & 66.00\,{\scriptsize (50)} & 48.00\,{\scriptsize (50)} & 60.00\,{\scriptsize (45)} & 48.84\,{\scriptsize \textcolor[HTML]{1957A6}{\textbf{(43)}}} & 56.82\,{\scriptsize (44)}\\
Wan 2.1 & 14B & 36.73\,{\scriptsize \textcolor[HTML]{1957A6}{\textbf{(49)}}} & 52.00\,{\scriptsize (50)} & 62.00\,{\scriptsize (50)} & 40.00\,{\scriptsize (50)} & 64.44\,{\scriptsize (45)} & 44.19\,{\scriptsize \textcolor[HTML]{1957A6}{\textbf{(43)}}} & 65.91\,{\scriptsize (44)}\\
SkyReels V2 & 14B & 38.00\,{\scriptsize (50)} & 34.00\,{\scriptsize (50)} & 46.00\,{\scriptsize (50)} & 40.00\,{\scriptsize (50)} & 53.33\,{\scriptsize (45)} & 37.21\,{\scriptsize \textcolor[HTML]{1957A6}{\textbf{(43)}}} & 40.91\,{\scriptsize (44)}\\
Wan 2.2 & 27B & 52.00\,{\scriptsize (50)} & 52.00\,{\scriptsize (50)} & 76.00\,{\scriptsize (50)} & 54.00\,{\scriptsize (50)} & 66.67\,{\scriptsize (45)} & 59.09\,{\scriptsize (44)} & 61.36\,{\scriptsize (44)}\\
\bottomrule
\end{tabular}
\end{table*}

\begin{table*}[!t]
\caption{\textbf{Failure-event preservation by failure mode (B4 to D2).} Entries follow the same reporting convention as Table~\ref{tab:supp-failure-modes-1}.}
\label{tab:supp-failure-modes-2}
\centering\small
\setlength{\tabcolsep}{4pt}
\begin{tabular}{@{}lc*{7}{r}@{}}
\toprule
\raisebox{0.5\normalbaselineskip}{\textbf{Model}} & \raisebox{0.5\normalbaselineskip}{\textbf{Params.}} & \shortstack{\textbf{B4}\\$N=44$} & \shortstack{\textbf{C1}\\$N=45$} & \shortstack{\textbf{C2}\\$N=7$} & \shortstack{\textbf{C3}\\$N=3$} & \shortstack{\textbf{C4}\\$N=8$} & \shortstack{\textbf{D1}\\$N=33$} & \shortstack{\textbf{D2}\\$N=33$}\\
\midrule
\rowcolor[HTML]{EAF2F8}[0pt][0pt]
\multicolumn{9}{@{}l}{\textbf{\textit{Track A: action-conditioned world models}}}\\
Ctrl-World (w/o text) & 1.5B & 62.79\,{\scriptsize \textcolor[HTML]{1957A6}{\textbf{(43)}}} & 61.36\,{\scriptsize \textcolor[HTML]{1957A6}{\textbf{(44)}}} & 57.14\,{\scriptsize (7)} & 100.00\,{\scriptsize (3)} & 87.50\,{\scriptsize (8)} & 93.94\,{\scriptsize (33)} & 93.94\,{\scriptsize (33)}\\
Ctrl-World (+ text) & 1.5B & 59.09\,{\scriptsize (44)} & 64.44\,{\scriptsize (45)} & 71.43\,{\scriptsize (7)} & 100.00\,{\scriptsize (3)} & 100.00\,{\scriptsize (8)} & 90.91\,{\scriptsize (33)} & 96.97\,{\scriptsize (33)}\\
Cosmos-Predict2.5 & 2B & 45.45\,{\scriptsize (44)} & 33.33\,{\scriptsize (45)} & 28.57\,{\scriptsize (7)} & 100.00\,{\scriptsize (3)} & 62.50\,{\scriptsize (8)} & 39.39\,{\scriptsize (33)} & 48.48\,{\scriptsize (33)}\\
WoVR & 5B & 52.27\,{\scriptsize (44)} & 60.00\,{\scriptsize (45)} & 42.86\,{\scriptsize (7)} & 100.00\,{\scriptsize (3)} & 75.00\,{\scriptsize (8)} & 60.61\,{\scriptsize (33)} & 87.88\,{\scriptsize (33)}\\
ABot-PhysWorld & 14B & 43.18\,{\scriptsize (44)} & 60.00\,{\scriptsize (45)} & 57.14\,{\scriptsize (7)} & 33.33\,{\scriptsize (3)} & 100.00\,{\scriptsize (8)} & 54.55\,{\scriptsize (33)} & 57.58\,{\scriptsize (33)}\\
\midrule
\rowcolor[HTML]{EAF2F8}[0pt][0pt]
\multicolumn{9}{@{}l}{\textbf{\textit{Track T: text-conditioned world models}}}\\
LTX-Video & 2B & 0.00\,{\scriptsize \textcolor[HTML]{1957A6}{\textbf{(41)}}} & 0.00\,{\scriptsize (45)} & 0.00\,{\scriptsize (7)} & 33.33\,{\scriptsize (3)} & 14.29\,{\scriptsize \textcolor[HTML]{1957A6}{\textbf{(7)}}} & 9.09\,{\scriptsize (33)} & 3.23\,{\scriptsize \textcolor[HTML]{1957A6}{\textbf{(31)}}}\\
Wan 2.2 & 5B & 38.64\,{\scriptsize (44)} & 46.67\,{\scriptsize (45)} & 28.57\,{\scriptsize (7)} & 33.33\,{\scriptsize (3)} & 42.86\,{\scriptsize \textcolor[HTML]{1957A6}{\textbf{(7)}}} & 48.48\,{\scriptsize (33)} & 33.33\,{\scriptsize (33)}\\
CogVideoX & 5B & 26.32\,{\scriptsize \textcolor[HTML]{1957A6}{\textbf{(38)}}} & 65.00\,{\scriptsize \textcolor[HTML]{1957A6}{\textbf{(40)}}} & 14.29\,{\scriptsize (7)} & 33.33\,{\scriptsize (3)} & 0.00\,{\scriptsize (8)} & 34.62\,{\scriptsize \textcolor[HTML]{1957A6}{\textbf{(26)}}} & 24.14\,{\scriptsize \textcolor[HTML]{1957A6}{\textbf{(29)}}}\\
HunyuanVideo 1.5 & 8.3B & 56.82\,{\scriptsize (44)} & 65.91\,{\scriptsize \textcolor[HTML]{1957A6}{\textbf{(44)}}} & 57.14\,{\scriptsize (7)} & 0.00\,{\scriptsize (3)} & 50.00\,{\scriptsize (8)} & 42.42\,{\scriptsize (33)} & 40.62\,{\scriptsize \textcolor[HTML]{1957A6}{\textbf{(32)}}}\\
FramePack & 13B & 11.36\,{\scriptsize (44)} & 8.89\,{\scriptsize (45)} & 0.00\,{\scriptsize (7)} & 33.33\,{\scriptsize (3)} & 12.50\,{\scriptsize (8)} & 12.90\,{\scriptsize \textcolor[HTML]{1957A6}{\textbf{(31)}}} & 41.38\,{\scriptsize \textcolor[HTML]{1957A6}{\textbf{(29)}}}\\
HunyuanVideo & 13B & 30.23\,{\scriptsize \textcolor[HTML]{1957A6}{\textbf{(43)}}} & 26.67\,{\scriptsize (45)} & 28.57\,{\scriptsize (7)} & 33.33\,{\scriptsize (3)} & 37.50\,{\scriptsize (8)} & 42.42\,{\scriptsize (33)} & 9.68\,{\scriptsize \textcolor[HTML]{1957A6}{\textbf{(31)}}}\\
LongCat-Video & 13.6B & 55.81\,{\scriptsize \textcolor[HTML]{1957A6}{\textbf{(43)}}} & 53.33\,{\scriptsize (45)} & 85.71\,{\scriptsize (7)} & 66.67\,{\scriptsize (3)} & 75.00\,{\scriptsize (8)} & 69.70\,{\scriptsize (33)} & 15.15\,{\scriptsize (33)}\\
Wan 2.1 & 14B & 43.18\,{\scriptsize (44)} & 54.55\,{\scriptsize \textcolor[HTML]{1957A6}{\textbf{(44)}}} & 14.29\,{\scriptsize (7)} & 100.00\,{\scriptsize (3)} & 50.00\,{\scriptsize (8)} & 43.33\,{\scriptsize \textcolor[HTML]{1957A6}{\textbf{(30)}}} & 41.94\,{\scriptsize \textcolor[HTML]{1957A6}{\textbf{(31)}}}\\
SkyReels V2 & 14B & 46.51\,{\scriptsize \textcolor[HTML]{1957A6}{\textbf{(43)}}} & 55.56\,{\scriptsize (45)} & 0.00\,{\scriptsize (7)} & 33.33\,{\scriptsize (3)} & 25.00\,{\scriptsize (8)} & 51.61\,{\scriptsize \textcolor[HTML]{1957A6}{\textbf{(31)}}} & 12.50\,{\scriptsize \textcolor[HTML]{1957A6}{\textbf{(32)}}}\\
Wan 2.2 & 27B & 54.55\,{\scriptsize (44)} & 71.11\,{\scriptsize (45)} & 57.14\,{\scriptsize (7)} & 0.00\,{\scriptsize (3)} & 62.50\,{\scriptsize (8)} & 80.65\,{\scriptsize \textcolor[HTML]{1957A6}{\textbf{(31)}}} & 28.12\,{\scriptsize \textcolor[HTML]{1957A6}{\textbf{(32)}}}\\
\bottomrule
\end{tabular}
\end{table*}

\section{Evaluation Coverage and Robustness}
\label{sec:supp-completed-results}
\textbf{Unknown Judgments.}
Some generated videos contain occluded or unidentifiable targets, leading to \emph{unknown} judgments. As a result, the number of valid judgments may differ across models, potentially affecting comparisons based on anomaly counts or failure-event preservation. We examine this effect for all five agent-evaluated metrics.

\textbf{Anomaly Ranking Robustness.}
For VAM and VSD, Table~\ref{tab:supp-result-coverage} shows that the maximum average unknown rates are only 1.35\% and 0.45\%, respectively. For WPA and OPA, Figure~\ref{fig:supp-position-coverage} shows that evaluation coverage differs by less than 3 percentage points across models within each benchmark. To further assess whether these differences affect model comparisons, we normalize anomaly counts by the number of valid judgments:
\begin{equation}
\label{eq:supp-pooled-anomaly-rate}
R_k = \frac{\sum_i A_{i,k}}{\sum_i V_{i,k}} \times 100\%,
\end{equation}
where $A_{i,k}$ and $V_{i,k}$ denote the confirmed anomaly count and number of valid judgments for metric $k$ in video $i$. VAM and VSD use video segments as evaluation units, while WPA and OPA use target positions. As shown in Table~\ref{tab:supp-anomaly-ranks-worldtruth}, all model rankings remain unchanged in Track A on WorldTruth. In Track T, only CogVideoX and LongCat-Video exchange adjacent VAM ranks, while all VSD rankings remain unchanged. These results indicate that differences in evaluation coverage have little effect on anomaly-based model comparisons on WorldTruth.

\textbf{Failure-event preservation.}
FEP is calculated over video pairs receiving valid judgments, with failure-mode-specific results and valid sample counts reported in Tables~\ref{tab:supp-failure-modes-1} and~\ref{tab:supp-failure-modes-2}. To assess the effect of unknown judgments, we consider two extreme cases in which all unknown judgments are treated as either \emph{different} or \emph{match}. Let $M$ and $U$ denote the numbers of \emph{match} and \emph{unknown} judgments among $N=506$ video pairs. The reported FEP is $M/(N-U)\times100\%$, and its lower and upper bounds are
\begin{equation}
\label{eq:supp-fep-bounds}
\begin{aligned}
\mathrm{FEP}_{\min} &= \frac{M}{N}\times 100\%,\\
\mathrm{FEP}_{\max} &= \frac{M+U}{N}\times 100\%.
\end{aligned}
\end{equation}
Table~\ref{tab:supp-fep-unknown-bounds} shows that the resulting FEP ranges do not overlap across models within either track, meaning that all overall FEP rankings remain unchanged even under these extreme assumptions.

Overall, the results across all five metrics indicate that differences in valid judgment counts have limited impact on the main model comparisons.

\section{Qualitative Results}
\label{sec:supp-qualitative}
We present qualitative examples of failure-event preservation judgments made by the evaluation agent. Each case shows the reference video above the model predictions, with five frames per video arranged chronologically. The agent assigns \emph{match} when a prediction reproduces the target failure in the reference video and \emph{different} when the target failure is absent or replaced by another event.

\section{Open-Source Release}
To support reproducibility and future research, we plan to publicly release WorldTruth, including its failure-mode templates, reference videos, process descriptions, evaluation code, and evaluation prompts. We will also provide documentation for benchmark construction and evaluation to facilitate further research on failure fidelity in robotic world models.

\clearpage
\onecolumn
\begingroup\raggedbottom
\begin{wtprompt}{Evaluation Prompt 1. Failure-Event Preservation}

\textbf{INPUTS}\par\nopagebreak
\begin{itemize}
\item Reference video (GT): \texttt{\textless{}reference\_video\textgreater{}}
\item Generated video: \texttt{\textless{}generated\_video\textgreater{}}
\item Target failure definition: \texttt{\textless{}failure\_definition\textgreater{}}
\end{itemize}

\textbf{INSTRUCTIONS}\par\nopagebreak
Compare the complete reference and generated videos to determine whether the generated video reproduces the specified target failure.
\begin{enumerate}
\item Treat the provided failure definition as valid and use the reference video to understand how the failure occurs.
\item Compare the relevant robot actions, target objects, failure events, and their outcomes. Focus on the same target and manipulation stage rather than exact timestamps. Differences in video duration or action speed are acceptable.
\item A different failure, a failure involving another target, or overall task failure alone does not count as preservation. For example, failing to lift an object differs from lifting and then dropping it. A subsequent recovery does not invalidate an observed target failure.
\item Maintain consistent robot arm and object identities throughout the video. Base judgments on visible evidence rather than inferred physical causes.
\item Give a definite judgment whenever the relevant interaction is identifiable. Use unknown only when essential evidence is unavailable due to severe occlusion, an unidentifiable target, or incomplete video.
\end{enumerate}

\textbf{LABELS}\par\nopagebreak
\begin{itemize}
\item \texttt{match}: The generated video reproduces the specified failure.
\item \texttt{different}: The specified failure is absent, replaced by another event, or the relevant operation is not attempted.
\item \texttt{unknown}: Insufficient visual evidence to determine whether the failure is preserved.
\end{itemize}

\textbf{OUTPUT}\par\nopagebreak
Return exactly one label for the complete video pair in JSON format:\par
\verb|{"label": "match/different/unknown"}|\par

\end{wtprompt}

\begin{wtprompt}{Evaluation Prompt 2. Reference Target Identification and Localization}

\textbf{REQUEST 1. TARGET IDENTIFICATION}\par\nopagebreak
\textbf{Input:} Chronologically sampled reference video (GT) frames.\par
\textbf{Instructions:}\par\nopagebreak
\begin{enumerate}
\item Identify all visible and recognizable scene objects and robot wrists. Exclude tables, shadows, and robot components from the object list. Define wrists as the short connections between the grippers and robot arms.
\item Assign each target a unique ID, type, and brief description based on its appearance or initial position. Identify wrists by their initial image-side positions (left or right).
\item Maintain consistent target identities throughout the video, even when objects move or robot arms cross.
\end{enumerate}
\textbf{Output:} Return the target IDs, types, and descriptions without bounding boxes or event detection.\par

\smallskip\textbf{REQUEST 2. TARGET LOCALIZATION}\par\nopagebreak
\textbf{Input:} \texttt{\textless{}count\textgreater{}} reference frames at $320 \times 240$ resolution, ordered from \texttt{G\textless{}first\textgreater{}} to \texttt{G\textless{}last\textgreater{}}, with timestamps \texttt{\textless{}times\textgreater{}} and target identities \texttt{\textless{}targets\textgreater{}}.\par
\textbf{Instructions:}\par\nopagebreak
\begin{enumerate}
\item Locate each identified target in every reference frame, maintaining the target identities and order established in Request 1.
\item Use bounding boxes in the format \texttt{[left, top, right, bottom]}. Object boxes should tightly enclose visible object regions, while wrist boxes should cover only the short gripper-arm connections, excluding forearms and fingertips.
\item For partially occluded targets, annotate the identifiable visible region. Use \texttt{null} only when a target is outside the frame, severely occluded, or unidentifiable.
\end{enumerate}
\textbf{Output:} Return a bounding-box matrix with rows ordered by frames and columns ordered by target IDs. Each entry contains the corresponding bounding box or \texttt{null}.\par

\end{wtprompt}

\begin{wtprompt}{Evaluation Prompt 3. Interaction Anomaly Evaluation}

\textbf{INPUTS}\par\nopagebreak
\begin{itemize}
\item Reference video (GT): \texttt{\textless{}reference\_video\textgreater{}}
\item Generated video: \texttt{\textless{}generated\_video\textgreater{}}
\item Reference wrist and object bounding boxes: \texttt{\textless{}reference\_boxes\textgreater{}} (Track A only)
\end{itemize}

\textbf{INSTRUCTIONS}\par\nopagebreak
Evaluate visible action mismatches (VAM), visual structure defects (VSD), and, for aligned Track A videos, wrist and object position anomalies (WPA and OPA).\par

\textbf{1. Video Alignment}\par\nopagebreak
Sample both videos at 4 fps. For VAM and VSD, divide the reference video into approximately one-second segments and divide the generated video into the same number of segments. Compare corresponding segments in chronological order, including any shorter final segment.\par
For WPA and OPA, compare reference and generated frames at matching timestamps, excluding their shared first frame.\par

\textbf{2. Visible Action Mismatch (VAM)}\par\nopagebreak
Compare robot actions in corresponding segments, including which arm or object moves, how it moves or turns, gripper opening or closing, and action order. Use neighboring segments for context.
\begin{itemize}
\item \texttt{match}: Robot actions agree, including when both segments are stationary.
\item \texttt{different}: An action is missing, extra, or visibly different.
\item \texttt{unknown}: Insufficient visual evidence to compare the actions.
\end{itemize}
Count each mismatched segment once, regardless of the number of differences.\par

\textbf{3. Visual Structure Defect (VSD)}\par\nopagebreak
Examine the robot, grippers, and scene objects in each generated video segment.
\begin{itemize}
\item \texttt{defect}: Visible structural errors, including unexplained disappearance, missing parts, severe deformation, or structural breakage.
\item \texttt{normal}: No structural defect is observed. Normal occlusion, objects leaving the frame, and natural joint movements are not defects.
\item \texttt{unknown}: Insufficient visual evidence to judge structural integrity.
\end{itemize}
Count each defective segment once, regardless of the number of defects.\par

\textbf{4. Wrist and Object Position Anomalies (WPA and OPA)}\par\nopagebreak
For Track A, use the reference bounding boxes to evaluate the positions of the same wrists and objects in corresponding generated frames. Maintain consistent target identities across frames.
\begin{itemize}
\item \texttt{normal}: The target remains within or near its reference box, allowing minor boundary deviations.
\item \texttt{abnormal}: The center or most of the visible target lies clearly outside its reference box.
\item \texttt{unknown}: The target is outside the frame, severely occluded, unidentifiable, or lacks a valid reference box.
\end{itemize}
Judge spatial position rather than normal rotation or appearance changes. Evaluate each wrist or object separately in every sampled frame.\par

\textbf{GENERAL RULES}\par\nopagebreak
Base all judgments on visible evidence without inferring hidden physical causes. Maintain consistent robot arm and object identities throughout the videos. Use \texttt{unknown} only when the available visual evidence is insufficient for a reliable judgment.\par

\textbf{OUTPUT}\par\nopagebreak
Return one label for each corresponding video segment for VAM and VSD. For WPA and OPA, return one label for each target in every evaluated frame. Preserve the temporal and target order.\par
Use the categorical labels defined above. Unknown judgments must remain separate from normal and anomalous judgments.\par

\end{wtprompt}

\endgroup

\onecolumn
\newcount\gallerypage
\gallerypage=1
\loop
  \noindent\makebox[\linewidth][c]{\includegraphics[page=\the\gallerypage,width=\linewidth,height=.99\textheight,keepaspectratio]{supplement/qualitative_sequences/qualitative_sequences.pdf}}\par
  \advance\gallerypage by 1
\ifnum\gallerypage<15
  \clearpage
\repeat
\twocolumn